\documentclass{xiaolab}
\usepackage[T1]{fontenc}
\usepackage{lmodern}
\usepackage{amsthm,bookmark,needspace,ragged2e}

\providecommand{\doi}[1]{\mbox{\href{https://doi.org/#1}{doi:\nolinkurl{#1}}}}

\hypersetup{
  pdftitle={Good Readers Can Be Poor Writers: KV Cache Reuse in Looped Language Models},
  pdfauthor={Mengqi Li, Xiao Li},
  pdfsubject={Preprint on KV cache reuse in looped language models},
  pdfkeywords={looped language models, test-time compute, recurrent inference, KV cache, prefix caching}
}

\makeatletter
\hypersetup{bookmarksnumbered=true}
\newcommand{\paperstarbookmark}[1]{\phantomsection\bookmark[dest=\@currentHref,level=1]{#1}}
\newcommand{\sectionspace}{\Needspace{6\baselineskip}}
\makeatother

\newtheorem{theorem}{Theorem}

\renewcommand{\arraystretch}{1.08}

\newcommand{\OverviewCaption}{\textbf{On cued DROP, second-pass KV helps prediction but hurts writing.} (a) Both branches run pass~2 from the same state at $P$. The writer reads first-pass KV from earlier tokens and saves its own second-pass KV at $P$ for later tokens. (b) The two ordinary policies differ by 66 exact matches. The split ($01$) gains 261 over shared $\mathrm{KV}_1$ ($00$) by changing only the predictor's read. It gains 327 over shared $\mathrm{KV}_2$ ($11$) by changing only the writer's read, altering 2,122 replies with identical first-token logits. Paired 95\% bootstrap intervals use the same Bonferroni correction for 44 contrasts as Table~\ref{tab:fixed}. The comparison between ordinary policies is descriptive.}

\title{Good Readers Can Be Poor Writers:\\KV Cache Reuse in Looped Language Models}
\authors{
Mengqi Li \quad Xiao Li\\
\texttt{mengqili1@link.cuhk.edu.cn, lixiao@cuhk.edu.cn}
}
\affiliations{The Chinese University of Hong Kong, Shenzhen}
\abstract{In looped Transformers, the same key-value (KV) cache read can raise answer accuracy through next-token prediction yet lower it through the state written for later tokens. Even with identical first-token logits, changing only the state saved at the last prompt token alters replies in five frozen models (Ouro-1.4B, Ouro-2.6B, ARLoop, Dory, and Inkling 2 Mini). We run Ouro's second pass twice from the same hidden state. The predictor selects the first token using earlier tokens' second-pass KV. The writer reads their first-pass KV to update the cache. On 9,536 DROP questions with an answer cue, this split in Ouro-2.6B gains 261 exact matches over using first-pass KV for both roles and 327 over using second-pass KV for both. The gains largely involve different questions. We measure how switching the writer's read changes stored KV on 256 unlabeled, uncued prompts per task. Fusing the mean change into vLLM's cache writes eliminates the extra pass. On new cued questions at 2.6B, this fixed KV offset improves exact-match accuracy over the split by 0.63 percentage points on DROP and 0.55 on HotpotQA. At 1.4B, it trails the split by 1.59 points on DROP. Projection precedes attention, so the branches can share KV even at their first differing read. For fixed causal reads of whole KV pairs, we prove when prefix cache reuse is exact and bound how far temporary writes propagate. Delaying one final-layer store past its first read changes second-token logits in all 256 trials despite byte-identical final KV rows.
}
\codelink{https://github.com/ElementQi/looped-kv}
\teaserfigure{%
  \includegraphics[width=\textwidth]{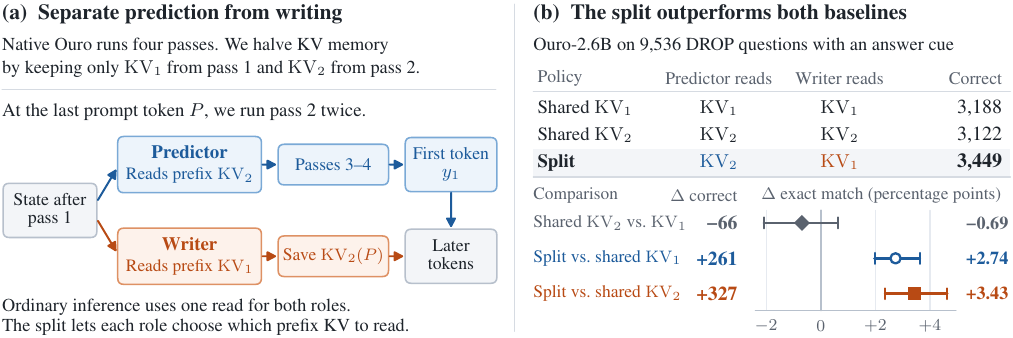}
  \caption{\OverviewCaption}\label{fig:overview}%
}

\begin{document}
\maketitle
\clearpage

\clubpenalty=10000\relax\widowpenalty=10000\relax

\section{Introduction}\label{sec:intro}
A looped language model applies the same layers several times to each token. In Ouro~\citep{ouro2025}, four passes produce four sets of keys and values (KV) per token. Retaining two sets halves KV memory~\citep{zhu2026docount}. The accuracy of a two-bank policy depends on how its reads shape the cache it will use at later positions~\citep{loopkv2026,kamovich2026history}.

The choice of prefix cache can reverse the ranking of two policies. On MMLU-Pro, we average accuracy over ten option orders. The winner on Ouro's native cache loses when each policy builds its own. This reversal holds at both model sizes with both answer encodings (Table~\ref{tab:prefix}). At 1.4B with the space and letter scored together, a 4.38-point lead becomes an 8.04-point deficit.

A single write can change an answer even when the first two tokens agree. In a DROP passage~\citep{dua2019drop}, the Buccaneers trail 17--3 at halftime. The question asks for the point deficit. Ouro-2.6B answers \texttt{10}. Changing only the KV written at the last prompt token yields the correct answer, \texttt{14}. Both runs produce identical first-token logits and emit a space followed by \texttt{1} before the final digit differs.

To isolate the two effects of a read, we run pass~2 twice from the same hidden state (Figure~\ref{fig:overview}). Prior work starts an extra writing pass from the pre-loop or post-loop state~\citep[Algorithm~4]{chen2026ode}. In a frozen model, we fix the prefix, depth and read schedule for later tokens. We vary only which history the predictor and writer read, choosing independently for each.

\paragraph{Main Contributions.}
\begin{description}\setlength{\itemsep}{1pt}\setlength{\parskip}{0pt}
\item[(C1)] \textbf{Opposing effects on answer accuracy.} On cued DROP, Ouro-2.6B benefits from second-pass KV for prediction and first-pass KV for writing. Of the 853 questions whose correctness varies across the four read combinations, only 34 depend on both choices. We trace the effect of the stored state across five models. On new DROP questions at 2.6B, the more accurate of two fixed KV offsets reproduces fewer of the split's replies (Tables~\ref{tab:fixed}--\ref{tab:confirm}, Appendix~\ref{app:complete}).
\item[(C2)] \textbf{Exact reuse and restoration.} Because projection precedes attention, two runs can share KV even at their first differing read. For fixed causal reads of whole KV pairs, we derive a necessary and sufficient condition for guaranteed reuse (Theorem~\ref{thm:copy}) and a tight propagation bound when changed projections expire (Theorem~\ref{thm:expiry}).
\item[(C3)] \textbf{Serving in vLLM~\citep{kwon2023pagedattention}.} Delaying one final-layer KV store past its first consumer changes second-token logits in all 256 trials despite byte-identical final KV rows. We measure the cost of delivering each write on time and show how convolutional state carries a change even after attention KV has been restored (Section~\ref{sec:execution}).
\end{description}

\sectionspace
\section{Preliminaries and Experimental Setup}\label{sec:setup}

\subsection{Looped inference and KV-cache policies}\label{sec:policies}
During \emph{prefill}, a server processes the prompt and caches KV. During \emph{decoding}, each generated token becomes the next input. Starting from embedding $h_0(i)$ at position $i$, pass $r$ maps $h_{r-1}(i)$ to $h_r(i)$ through $D$ shared Transformer layers. The final pass produces the next-token logits.

At layer $\ell$, the attention module projects keys $K_{r,\ell}(i)$ and values $V_{r,\ell}(i)$ from its input \emph{before} reading earlier positions. It also uses this fresh pair to attend to the current token. In both multi-head and grouped-query attention (MHA and GQA), we cache the tensors for the KV heads. The query and output projections are transient. Together the $D$ pairs form the pass-$r$ \emph{KV write}
\[
 \mathrm{KV}_r(i)=\bigl((K_{r,\ell}(i),V_{r,\ell}(i))\bigr)_{\ell=1}^{D}.
\]
A \emph{KV bank} $\mathrm{KV}_r$ stores these writes across positions. Hybrid models can also retain convolutional state (Section~\ref{sec:hybrid}). A different read at layer $\ell$ can immediately change its output. For $\ell<D$, the first projection it can affect on that pass is at layer $\ell+1$. By the final read, $\mathrm{KV}_r(i)$ is already fixed.

For four-pass Ouro~\citep{ouro2025}, schedule $s_1s_2s_3s_4$ means pass $r$ reads $\mathrm{KV}_{s_r}$ at earlier positions. Native $1234$ retains four banks. Two-bank $1222$, whose prefix reads match SinkLoop's shallow-copy control at $u=1$~\citep[Tables~1 and 5]{zhang2026sinkloop}, first departs from $1234$ on pass~3, after both retained banks are complete. \par Under $1133$, pass~2 reads $\mathrm{KV}_1$ instead of $\mathrm{KV}_2$. Although pass~2's write is discarded, its hidden state $h_2(i)$ enters pass~3 and can change $\mathrm{KV}_3(i)$, which later tokens read.

We compare these two policies on 1,280 MMLU-Pro questions~\citep{wang2024mmlupro} with Ouro-1.4B, scoring each letter with its leading space and averaging over ten option orders. On native prefixes, $1133$ scores 34.94\% against 30.56\% for $1222$. Switching pass~2 to $\mathrm{KV}_1$ at each prefix position while retaining earlier native $\mathrm{KV}_3$ for pass~3 reduces $1133$ to 27.46\%. Propagating each revised write to later prefix positions reduces it further to 22.52\% (Table~\ref{tab:prefix}).

\subsection{Separating prediction and writing at \texorpdfstring{$P$}{P}}\label{sec:last-token}
Let $P$ denote the prompt length and $y_m$ the $m$th output token. We build the \emph{strict prefix} ($i<P$) with the first two passes of $1222$. Both banks match native inference. The last prompt token $P$ predicts $y_1$. At $S=P+1$, the model processes $y_1$ to predict $y_2$. All generated tokens follow $1222$, so passes~2--4 at $S$ can read $\mathrm{KV}_2(P)$.

At $P$, both branches start pass~2 from $h_1(P)$. The \emph{predictor branch} continues through passes~3--4, both reading $\mathrm{KV}_2$, to predict $y_1$. The \emph{writer branch} stores $\mathrm{KV}_2(P)$ and discards its own $h_2(P)$. We index pass~2 reads by $bt$ (writer $b$ first, predictor $t$ second), with $0$ for $\mathrm{KV}_1$ and $1$ for $\mathrm{KV}_2$. Ordinary $00$ and $11$ use a single branch ($1122$ and $1222$ at $P$, respectively). The \emph{split} $01$ predicts as $11$ and writes as $00$, while $10$ reverses the roles. \emph{Copy} predicts as $11$ and stores $\mathrm{KV}_1(P)$ in the $\mathrm{KV}_2(P)$ slot without an extra pass.

For prompt $x$, let $a=y_1$ and let $u$ denote the remaining token IDs, possibly empty. Fix the strict prefix, generated-token reader and arithmetic. Assume sampling depends only on token history and current logits, and stopping only on emitted IDs and the length cap. Since the predictor passes only $a$ to subsequent decoding, the answer distribution factors into the first-token distribution $q_t$ and the conditional suffix law $Q_b$,
\begin{equation}\label{eq:factor}
 \Pr_{bt}(a,u\mid x)=q_t(a\mid x)\,Q_b(u\mid x,a).
\end{equation}
Under greedy decoding with fixed tie breaking, the same write and first ID force identical answers on the same prompt. A shared predictor guarantees identical first-token logits but allows different suffixes.

\subsection{Experimental setup}\label{sec:exp-setup}
\paragraph{Models and serving engines.}
We evaluate frozen BF16 Ouro-1.4B and Ouro-2.6B~\citep{ouro2025} in vLLM~0.11.1 on NVIDIA A800 GPUs for paired accuracy (matched batches of eight, prefix caching disabled). We use vLLM~0.12.0 for queues on A800 and RTX~3090 GPUs and test store ordering on RTX~3090. Our controls use native vLLM with ARLoop-1.2B~\citep{yao2026arloop}, Dory1.0-4B (Dory)~\citep{fishman2026dory} and Inkling~2 Mini (Mini)~\citep{inkling2026mini}.

\paragraph{Benchmarks, prompts, and scoring.}
We estimate offsets on 256 unlabeled prompts per task. We test 9,536 DROP~\citep{dua2019drop} and 1,280 HotpotQA distractor~\citep{yang2018hotpotqa} development questions with and without the cue \texttt{Final answer:} at the end of the prompt. Follow-up panels exclude earlier questions and calibration passages. They cover 16,384 DROP and 6,384 HotpotQA questions. For free responses on both tasks, Ouro decodes greedily for up to 64 token IDs. Malformed or non-stopping replies score zero exact match (EM). Controls include MMLU-Pro (1,280), GSM8K~\citep{cobbe2021gsm8k} (1,191) and SVAMP (1,000). Appendices~\ref{app:eval} and~\ref{app:runtime} give the protocols.

We use 200,000 paired bootstrap draws by DROP passage or HotpotQA question for simultaneous 95\% intervals. Table~\ref{tab:fixed} reports 24 of 44 Bonferroni contrasts. Table~\ref{tab:confirm} uses a separate family of six.

\phantomsection
\paragraph{Policy selection.}\label{sec:choosing}
We maximize greedy EM on 768 cued DROP training questions, one per passage. We consider three nested two-bank families, each with a separate choice of strict-prefix schedule. The first uses the same reader at $P$ and on generated tokens (25 choices). The second allows a different schedule at $P$ (152 choices). The third also permits separate predictor and writer reads at $P$ (304 choices). By Equation~\ref{eq:factor}, candidates with a common prefix, reader, write and first ID can share a suffix. At 2.6B this reduces $768\times304$ runs to 56,744 continuations. The 152 single-branch policies miss 4,570 continuations that require pairing a write with another predictor's first ID.

\Needspace{18\baselineskip}
\section{Separating Prediction and Writing}\label{sec:split}
\subsection{Opposing effects cancel in ordinary inference}\label{sec:compare}
On cued DROP, switching both reads from $\mathrm{KV}_1$ to $\mathrm{KV}_2$ reduces Ouro-2.6B's exact matches by 66. We isolate each effect by crossing the reads. Each $C_{bt}$ counts matches out of 9,536 (Table~\ref{tab:fixed}).
\[
\renewcommand{\arraystretch}{1.15}\setlength{\tabcolsep}{10pt}
\begin{array}{@{}lcc@{}}
 \toprule
 &\multicolumn{2}{c}{\text{Predictor reads}}\\
 \cmidrule(l){2-3}
 \text{Writer reads} & \mathrm{KV}_1 & \mathrm{KV}_2\\
 \midrule
 \mathrm{KV}_1 & C_{00}=3{,}188 & C_{01}=3{,}449\\
 \mathrm{KV}_2 & C_{10}=2{,}869 & C_{11}=3{,}122\\
 \bottomrule
\end{array}
\]
Changing the predictor first along $00\to01\to11$ gives
\[
 C_{11}-C_{00} =
 \underbrace{(C_{01}-C_{00})}_{\text{predict}\ +261}
 +\underbrace{(C_{11}-C_{01})}_{\text{write}\ -327}
 =-66.
\]
The signs persist along $00\to10\to11$. Changing the write first loses 319 answers, and changing the prediction gains 253.

\emph{The two effects largely involve different questions.} Of the 853 questions whose correctness varies across the four cells, 496 depend only on the write, 323 only on prediction and 34 on both.

Figure~\ref{fig:overview}(b) compares $01$ against $11$, reversing the $-327$ term above. The two policies have identical first-token logits but differ on 2,122 stopped or capped replies and 2,069 parsed outcomes, counting invalid replies as one failure outcome. Replacing $11$'s write with $01$'s gains 420 answers and loses 93. Both replies are valid in 416 of the 420 gains. Changing the predictor from $00$ to $01$ gains 303 and loses 42 (Table~\ref{tab:paired}).

\begin{table*}[htb]\centering\footnotesize
\caption{\textbf{The largest gain over $11$ occurs on cued DROP.} Counts are exact matches out of 9,536 DROP or 1,280 HotpotQA questions. Native $1234$ retains four banks. The gains over $00$ and $11$ isolate prediction and writing, respectively (Figure~\ref{fig:overview}). Gains are in percentage points with simultaneous 95\% intervals across 44 contrasts.}\label{tab:fixed}
\setlength{\tabcolsep}{1.4pt}
\begin{tabular*}{\textwidth}{@{}l@{\hspace{5pt}}l@{\extracolsep{\fill}\hspace{3.5pt}}crrrrrrr@{\hspace{2.5pt}}lr@{\hspace{2.5pt}}lr@{\hspace{2.5pt}}l@{}}
\toprule
 & & & \multicolumn{1}{c}{Native} & \multicolumn{5}{c}{Two banks} & \multicolumn{6}{c}{Gain of $01$ over each control}\\
\cmidrule(lr){4-4}\cmidrule(lr){5-9}\cmidrule(l){10-15}
Task & Ouro & Cued? & $1234$ & $11$ & $00$ & $10$ & Copy & $01$ & \multicolumn{2}{c}{$11$} & \multicolumn{2}{c}{$00$} & \multicolumn{2}{c}{Copy}\\
\midrule
DROP & 2.6B & Yes & 2,439 & 3,122 & 3,188 & 2,869 & 3,394 & 3,449 & $3.43$ & $[2.36,4.63]$ & $2.74$ & $[1.97,3.62]$ & $0.58$ & $[-0.23,1.42]$\\
 & & No & -- & 2,645 & 2,734 & 2,591 & 2,673 & 2,817 & $1.80$ & $[1.11,2.57]$ & $0.87$ & $[-0.13,1.94]$ & $1.51$ & $[0.88,2.18]$\\
 & 1.4B & Yes & 2,227 & 2,021 & 1,812 & 1,660 & 2,265 & 2,165 & $1.51$ & $[0.67,2.40]$ & $3.70$ & $[2.80,4.72]$ & $-1.05$ & $[-2.06,-0.09]$\\
 & & No & -- & 1,557 & 1,763 & 1,760 & 1,458 & 1,562 & $0.05$ & $[-0.37,0.48]$ & $-2.11$ & $[-3.07,-1.16]$ & $1.09$ & $[0.43,1.76]$\\
\addlinespace
HotpotQA & 2.6B & Yes & 538 & 503 & 444 & 446 & 496 & 499 & $-0.31$ & $[-1.09,0.39]$ & $4.30$ & $[2.27,6.56]$ & $0.23$ & $[-0.86,1.33]$\\
 & & No & 477 & 417 & 543 & 536 & 415 & 425 & $0.62$ & $[-0.31,1.64]$ & $-9.22$ & $[-12.03,-6.48]$ & $0.78$ & $[-0.47,2.11]$\\
 & 1.4B & Yes & 423 & 277 & 170 & 171 & 279 & 276 & $-0.08$ & $[-0.70,0.47]$ & $8.28$ & $[5.86,10.94]$ & $-0.23$ & $[-1.41,0.86]$\\
 & & No & 429 & 18 & 42 & 41 & 18 & 18 & $0.00$ & $[0.00,0.00]$ & $-1.88$ & $[-3.28,-0.70]$ & $0.00$ & $[0.00,0.00]$\\
\bottomrule
\end{tabular*}
\end{table*}

\paragraph{Selection by accuracy and loss.}
At 2.6B the three policy families select $11$, $00$ and $01$, respectively (Table~\ref{tab:select}). At 1.4B both larger families select the same ordinary policy.
At 2.6B, the policy selected by reference cross-entropy from 304 candidates differs from $01$ only on pass~4 of generated tokens but solves 558 fewer development questions.

\paragraph{Sensitivity to task and model size.}
On a stricter 2,312-question DROP subset (Appendix~\ref{app:questions}), $01$ solves 838 versus 777 ($11$), 743 ($00$) and 825 (Copy). On cued DROP at 1.4B, Copy solves 100 more questions than $01$. Native $1234$ outperforms $01$ in all four HotpotQA settings (Table~\ref{tab:fixed}).

\paragraph{Agreement on the first token.}
When $00$ and $11$ agree on the first ID, $01$ reproduces $00$ by Equation~\ref{eq:factor}. The predictor's entire net gain of 261 comes from the 843 disagreements (61 to 322 exact matches). Switching the writer next gains one on these questions but loses 328 on the 8,693 agreements (Table~\ref{tab:first}).
A post hoc rule selecting $00$ on agreement and $11$ otherwise reproduces 9,408 split replies and solves 3,450 questions. The rule requires both ordinary first-token predictions, whereas $01$ stops its writer after pass~2.

\begin{table}[!htb]\centering\small
\caption{\textbf{Switching the writer ($01\to11$) costs 328 exact matches on first-token agreement and gains one on disagreement.} Entries count exact matches on cued DROP (Ouro-2.6B), grouped by whether $00$ and $11$ emit the same first token.}\label{tab:first}
\setlength{\tabcolsep}{11pt}
\begin{tabular}{@{}lrrrr@{}}
\toprule
First IDs & Questions & $00$ & $01$ & $11$\\\midrule
Agree & 8,693 & 3,127 & 3,127 & 2,799\\
Differ & 843 & 61 & 322 & 323\\
\midrule
Total & 9,536 & 3,188 & 3,449 & 3,122\\
\bottomrule
\end{tabular}
\end{table}

\subsection{Tracing how one write alters complete answers}\label{sec:propagation}
In the football example, $11$ and Copy answer \texttt{10}, while $00$ and $01$ answer \texttt{14}. By the time the model predicts the final digit, it can read both the original write $\mathrm{KV}_2(P)$ and its descendant $\mathrm{KV}_2(S)$, produced while processing the space $y_1$. All four runs agree on $y_2$ (the digit \texttt{1}).

\paragraph{Direct and inherited effects.}
After processing $y_1$, we fix $y_2$ to $11$'s choice and transfer one write from $01$ into $11$. Either transfer corrects the football answer. On cued DROP at 2.6B, transferring $\mathrm{KV}_2(S)$ changes 602 replies and gains 16 answers net. Transferring $\mathrm{KV}_2(P)$ gains 245, a difference of 229 answers or $2.40$ points $[1.79,3.10]$. The original write has the larger effect for either choice of $y_2$ at both sizes (Table~\ref{tab:paths}).

\paragraph{Contribution of the first differing token.}
Starting from $11$, we substitute $01$'s first differing ID and continue with $11$'s cache. This gains 394 answers and loses 93. Switching to $01$'s cache at that step adds 26 more ($301+26=327$). Newline substitutions account for a net 252 of the 301. Digit substitutions, as in the football example, contribute 44, with an interval spanning zero (Table~\ref{tab:paths}).

\paragraph{Cross-architecture controls.}
We retain all banks, fix the predictor and change the state saved at $P$. This includes downstream KV in Dory and Mini and convolution history in Mini. ARLoop-1.2B changes 529 of 1,191 GSM8K replies (40 gains and 47 losses) and Dory changes 5,685 of 16,163 DROP replies (648 gains and 646 losses). On 2,048 cued DROP training questions, Mini gains 67 on joined messages but loses 41 under the prespecified first-complete-text rule. On a separate 2,093-question panel, only the recurrent exchange reproduces the full intervention in 637 of 830 changed Dory replies and 374 of 490 changed Mini replies. Only the downstream exchange does so in 19 and 7 cases, respectively (Appendix~\ref{app:complete}).

\subsection{Removing the extra pass with a fixed KV offset}\label{sec:mean}
On cued DROP at 2.6B, the split's advantage over Copy is $0.58$ points $[-0.23,1.42]$. We test whether a single offset can approximate the writer's contribution across prompts. Let $U_b(x)$ collect the $D$ pre-rotation pass~2 KV pairs at $P$ under writer bit $b$. From $n=256$ unlabeled prompts per task we estimate
\[
  \bar\delta=\frac{1}{n}\sum_{i=1}^{n}\bigl(U_0(x_i)-U_1(x_i)\bigr).
\]
We run $11$ and apply $\bar\delta$ only to the cache copy, rotating the keys of $U_1(x)+\bar\delta$ before storage. The predictor uses the original projections, preserving first-token logits under matched arithmetic. The layer~1 offset vanishes because its projection precedes the changed read. KV Cache Steering~\citep[Sec.~3]{belitsky2025cache} contrasts different prompts, whereas each difference in $\bar\delta$ pairs two reads of the same prompt.

We estimate \emph{Cue} with \texttt{Final answer:} in the calibration prompts and \emph{Plain} without it. Both use the cue at test time. On 9,536 DROP questions at 2.6B, Cue reproduces the split more closely (1,028 differing replies versus 1,546 for Plain), but Plain solves more questions (3,554 versus 3,445).

\begin{table*}[htb]\centering\small
\caption{\textbf{Plain outperforms the split ($01$) on new cued questions at 2.6B.} We omit the cue only when calibrating Plain (256 prompts per task). Paired EM gains (percentage points) have joint 95\% intervals over six planned contrasts.}\label{tab:confirm}
\setlength{\tabcolsep}{3pt}
\begin{tabular*}{\linewidth}{@{}l@{\extracolsep{\fill}}rrrrrr@{\hspace{2.5pt}}lr@{\hspace{2.5pt}}lr@{\hspace{2.5pt}}l@{}}
\toprule
& & \multicolumn{4}{c}{Correct answers} & \multicolumn{6}{c}{Plain minus}\\
\cmidrule(lr){3-6}\cmidrule(l){7-12}
Task & Questions & $11$ & $01$ & Cue & Plain & \multicolumn{2}{c}{$11$} & \multicolumn{2}{c}{$01$} & \multicolumn{2}{c}{Cue}\\
\midrule
DROP & 16,384 & 5,412 & 6,021 & 6,021 & 6,125 & $4.35$ & $[3.81,4.91]$ & $0.63$ & $[0.25,1.03]$ & $0.63$ & $[0.29,0.98]$\\
\addlinespace[2pt]
HotpotQA & 6,384 & 3,319 & 3,331 & 3,341 & 3,366 & $0.74$ & $[0.36,1.13]$ & $0.55$ & $[0.16,0.94]$ & $0.39$ & $[0.03,0.75]$\\
\bottomrule
\end{tabular*}
\end{table*}

\paragraph{New questions and answer format.}
Plain yields higher EM than $11$, $01$ and Cue on both new panels at 2.6B (Table~\ref{tab:confirm}). Earlier studies used the passages for 16,377 of the 16,384 DROP questions. Each HotpotQA question has two new supporting articles and at least one previously seen distractor. Cue reproduces 885 more split replies than Plain on DROP yet solves 104 fewer questions.

On DROP at 2.6B, switching the value offset from Cue to Plain with $11$'s keys fixed gains 175 matches. Pairs valid under both Plain and $11$ account for 709 of the 713 net gains on DROP and 16 of 47 on HotpotQA (Table~\ref{tab:newpairs}). On DROP at 1.4B, Plain trails the split by 1.59 points and $11$ by 0.51. On HotpotQA at 2.6B it trails native $1234$ and uncued $00$ (Table~\ref{tab:variants}).

Removing trailing units such as \emph{yards} by numeral extraction reduces Plain's DROP gain at 2.6B from 713 to 339 over $11$ and from 104 to 70 over $01$. Only the contrast against $11$ retains a positive lower confidence bound. To isolate digit choice, we supply a space, require five digits and score the reference-length prefix on the 8,914 integer-reference DROP questions from Table~\ref{tab:confirm}.
Relative to $11$ at 2.6B, the split gains 541 exact matches in free generation and 104 digit prefixes under constrained decoding. Plain gains 619 exact matches in free generation. It matches 171 more prefixes than $11$ and 67 more than $01$. At 1.4B, the split gains 202 free-response matches over $11$ but loses 67 digit prefixes (Appendix~\ref{app:offset}).

On 1,000 SVAMP problems~\citep{patel2021svamp} with the DROP prompt and offsets, we require a single number. At 2.6B, Plain gains 31 exact matches over $11$. Pairs giving the same integer with extra words in one reply account for 23 net gains. The digit-prefix interval spans zero on 986 eligible questions.

\sectionspace
\section{Exact Reuse and Restoration}\label{sec:reuse}
Projection before attention determines which updates can be reused and how far a changed read can propagate.

\subsection{Exact reuse under fixed reads}\label{sec:equal}
Number the $M$ layer updates at each position in execution order. For four-pass Ouro, $M=4D$ and $j=(r-1)D+\ell$. At update $j$ of position $i$, two schedules read source projections $p_{ijv},q_{ijv}\in\{0,\ldots,M\}$ at each $v<i$, with zero denoting absence. A read of $\mathrm{KV}_{s_r}$ at layer $\ell$ uses index $(s_r-1)D+\ell$. Schedules fix these indices before execution and enter the computation only through these reads.

Let $B_{ij}$ flag a read with different source indices or a common source whose projection lacks an equality guarantee. Scanning positions in causal order gives the first such update $f_i$,
\begin{align}
 B_{ij} &\iff \exists\, v<i\quad (
 p_{ijv}\ne q_{ijv}\ \text{or}\ p_{ijv}>f_v),\nonumber\\
 f_i &=\min\bigl(\{M+1\}\cup\{j:B_{ij}\}\bigr),
 \label{eq:cut}
\end{align}
with $f_1=M+1$. The strict test $p_{ijv}>f_v$ reflects projection before attention. If $f_v=25$, projection~25 remains reusable because its input agrees. Projection~26 can differ, though particular weights or inputs may still give equal values.

\sectionspace
\begin{theorem}[Exact reuse for fixed reads]\label{thm:copy}
Fix two finite causal read schedules as in Equation~\ref{eq:cut}. Compare exact executions with common real inputs, positions, parameters and local updates. Each update projects fresh KV before attention. All dependence on other positions passes through the prescribed whole KV pairs. The projection at $(i,j)$ is guaranteed identical for every admissible decoder and common real input if and only if $j\le f_i$. The post-update state has this guarantee if and only if $j<f_i$.
\end{theorem}

\paragraph{Proof idea.}
Induction on positions and updates gives identical projection inputs through $f_i$. For necessity, we construct one tied attention head with shared RMS normalization. Input coordinates induce position-dependent derivatives. Under a common input perturbation, the last mismatched predecessor contributes a polynomial term that earlier positions cannot cancel. One input separates all projections and states beyond their respective cutoffs simultaneously, even with different masks (Appendix~\ref{app:copy}).

\paragraph{Consequences for the split and prefix caching.}
With a nonempty visible prefix, the earliest update at which the branches can differ is $f_P=D+1$. They share $h_1(P)$ and the first projection of pass~2, but the second projection can differ. Symbolic value numbering~\citep{gulwani2007value} finds the same equalities in our tests.

Policies $1131$ and $1133$ first differ after both retained banks are complete. The policies give different replies on 220 of 256 prompt--model pairs, yet exchanging their prefix pages preserves all 512 replies. Substituting pages from $1113$ changes 454 replies because the read that builds $\mathrm{KV}_3$ differs even though the retained indices agree (Appendix~\ref{app:classes}).
The cutoff groups eleven uniform two-bank policies into five prefix-cache compatibility classes.

\paragraph{Linear-time restart rule.}
At position $i$, the server retains valid projections through $\min(M,f_i)$. It can skip $i$ if these supply all required KV and no state is needed. Otherwise it resumes from the latest saved state after $k<f_i$ for which all required projections through $k$ remain available and valid, or from the input if none qualifies. It then runs the remaining updates under the target schedule, retaining each version until its last read. Byte equality also requires matching arithmetic, kernels and operand order (Appendix~\ref{app:visibility}). The scan is linear in updates and read edges, with one cutoff per position. If both schedules expose the same block $H$ with a common source index $p$ throughout, the block passes exactly when $p\le\min_{v\in H}f_v$.

\begin{figure*}[htb]\centering
\includegraphics[width=\textwidth]{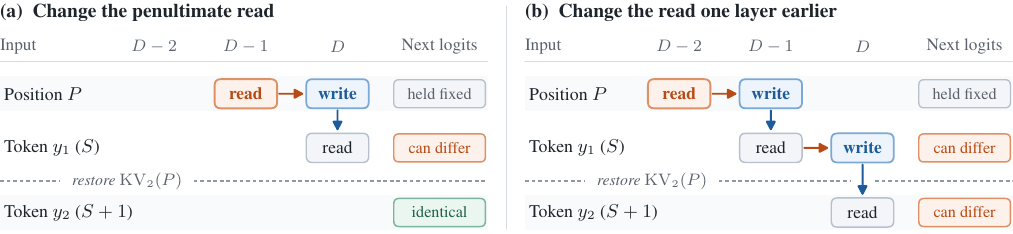}
\caption{\textbf{A change can persist after the original write is restored.} With the first prediction and input IDs fixed, we change one read at $P$ and restore $\mathrm{KV}_2(P)$ after processing $y_1$ at $S$. (a) A change at $D-1$ can affect the second prediction but leaves $\mathrm{KV}_2(S)$ intact. (b) A change at $D-2$ can reach the final projection at $S$ and affect the third prediction.}\label{fig:path}
\end{figure*}

\subsection{Propagation after a temporary change}
In Figure~\ref{fig:path}(b), restoring the write at $P$ leaves a changed projection at $S$. Under dense attention, even a token arbitrarily far away can read that version. We therefore bound how long each changed projection remains visible, including those at later positions.

\Needspace{14\baselineskip}
\begin{theorem}[Last potentially affected prediction]\label{thm:expiry}
On a common token history, change one read at $P$ in layer $D-k$ of the last writing stack, $0\le k<D$. Keep all other read schedules, masks and updates fixed. Earlier stacks agree and cannot read this stack's writes. The last writing stack projects before attention and communicates across positions only by same-layer attention. Later scoring may read these projections under the same limits but transmits no further state.

\Needspace{8\baselineskip}
For each $j=1,\ldots,k$, fix a nonnegative integer $w_j$. A changed projection at layer $D-k+j$ and position $v\ge P$ may be read at $i>v$ only if $i-v\le w_j$. Beyond that distance supply the ordinary projection on the same history, including for descendants. Output $m$ is predicted at $P+m-1$. The logits agree for every $m>K$, where
\begin{equation}\label{eq:expiry}
 K=1+\sum_{j=1}^{k}w_j.
\end{equation}
Dense reads can attain the bound on sufficiently long histories, even with tied attention.
\end{theorem}

\paragraph{Proof idea.}
At the changed layer, only $P$'s state can differ. If differences in the preceding layer end at $P+a$, then beyond $P+a+w_j$ both the local input and all visible projections agree. Each layer thus extends the reach by at most $w_j$. A monotone construction with positive attention weights attains the bound (Appendix~\ref{app:expiry}).

A sliding window of width $W$ including self~\citep[Figure~1]{jiang2023mistral} gives a reach of $k(W-1)$ across $k$ layers in a looped stack~\citep[Theorem~1(3)]{josyula2026causal}. Equation~\ref{eq:expiry} gives the same horizon under full attention when $w_j=W-1$. Older positions remain visible through their ordinary projections (Section~\ref{sec:temporary}).

\paragraph{Sharing a suffix.}
Two greedy runs matching on the first $K$ IDs have identical next logits. Fixed tie breaking then forces identical suffixes by induction. With a common sampling kernel and token-based stopping rule, the continuation laws agree on every shared prefix of length $K$. For output prefixes padded after stopping, total variation distance remains constant after step $K$ (Appendix~\ref{app:expiry}).

\sectionspace
\section{Delivering the Right Write in vLLM}\label{sec:execution}
With matched batches and arithmetic, $01$ and $11$ produce identical first-token logits but can write different KV. In vLLM, a stale read can change second-token logits even when the final KV rows agree.

\subsection{Scheduling writes before their first consumer}
For split $01$, pass~1 at $S$ reads only the unchanged bank $\mathrm{KV}_1$. After predicting $y_1$, the server can overlap the deferred pass~2 writer at $P$ with pass~2 at $S$ under the generated-token schedule $1222$. Each layer proceeds in three steps.
\begin{enumerate}\setlength{\itemsep}{1pt}\setlength{\parskip}{0pt}
\item Project both inputs and store the new pass~2 KV at $P$ and $S$ \emph{before} either attention read.
\item At $P$, read earlier $\mathrm{KV}_1$. At $S$, read earlier $\mathrm{KV}_2$, including the new $\mathrm{KV}_2(P)$. Both use fresh self KV.
\item Complete the layer at both positions. After layer $D$, discard the writer branch's final hidden state at $P$ and continue from $S$.
\end{enumerate}
As in the schedule of \citet[Appendix~F]{gong2026loopbehind}, $P$ never depends on $S$. Layerwise induction gives the same result as completing $P$ first. For Ouro-2.6B, saving $h_1(P)$ in BF16 costs 4\,KiB per active request versus 384\,KiB for a full extra KV row.

\paragraph{Effect of a late store.}
In vLLM~0.12.0 on RTX~3090 (128 DROP prompts per Ouro size), we delay one store at $P$ so $S$ reads the predictor's pass~2 KV from prefill before the writer replaces it. We force the on-time run's $y_2$ to isolate the effect on $y_3$. At layer $D$, final KV rows at $P$ and $S$ remain byte-identical, yet second-token logits change in all 256 trials, flipping two argmax token IDs for $y_2$. All third-token logits match. At $D-1$, the change reaches the final projection at $S$. Final KV rows and both logit vectors change in every trial, although 251 of 256 argmax IDs for $y_2$ agree. Restoring store-before-read order recovers every logit vector (Appendix~\ref{app:visibility}).

\sectionspace
\subsection{Serving cost and answer quality}\label{sec:cost}
With synchronous decoding and an unchunked prompt of length $P$, emitting $L$ IDs under $11$ requires $2(P-1)+4L$ single-token stack evaluations. At fixed $L$, the split adds one evaluation regardless of $P$ (490 versus 491 for the DROP example with $P=236$, $L=5$, Appendix~\ref{app:visibility}).

\paragraph{Packing both branches.}
When the policy is known during prefill, duplicating $h_1(P)$ lets one attention call serve both pass~2 queries. Each query uses its own fresh self KV. Only the writer stores $\mathrm{KV}_2(P)$, and only the predictor continues to pass~3. On one RTX~3090 serving 128 DROP requests (four admitted every two engine steps), packing reduces queue completion time with natural stops by 13.8\% (1.4B) and 13.5\% (2.6B) relative to separate calls, with identical outputs. Packed execution takes 5.0\% and 1.9\% longer than ordinary $11$. With eight outputs per request, matching the projection kernels of $11$ to the split narrows the gaps from 4.10\% and 3.98\% to 0.43\% and 0.49\% (Table~\ref{tab:time}).

\paragraph{Fused KV offset under continuous batching.}
Fusing $\bar\delta$ into key rotation and paged KV writes removes the extra pass. On 9,536 cued DROP requests under asynchronous scheduling and preemption, Cue gains 3.41 EM points $[2.48,4.44]$ over $11$ on A800 at 2.6B (Table~\ref{tab:queues}). On RTX~3090, Plain gains 4.36 points $[3.46,5.37]$ over $11$ at 2.6B but loses 0.50 $[-0.95,-0.09]$ at 1.4B. Different stopping times change batch shapes. At 2.6B on this GPU, Plain and $11$ differ on 1,295 first-token logit vectors and 11 first token IDs. In a separate 128-request queue at 2.6B with eight outputs each, Plain adds $0.79\%$ to completion time relative to $11$ (Table~\ref{tab:summary}).

\begin{table}[htb]\centering\small
\caption{\textbf{Two-bank serving on RTX~3090 (Ouro-2.6B, cued DROP).} Accuracy uses 9,536 development questions with preemption (Table~\ref{tab:queues}). Timing uses 128 prompts from the training split without preemption. Each study compares against its own ordinary $11$ runs (ten rounds for packed $01$, twelve for Copy, Cue and Plain). $^\dagger$\,Packed $01$ uses batch-invariant projections for queued accuracy and tuned projections for timing relative to ordinary $11$. Against matched $11$ projections, the eight-output gap is $+0.49\%$ (Table~\ref{tab:time}).}\label{tab:summary}
\setlength{\tabcolsep}{14pt}
\begin{tabular}{@{}lrrr@{}}
\toprule
 & & \multicolumn{2}{c}{Queue time vs.\ $11$}\\
\cmidrule(l){3-4}
Policy & Correct & 8 outputs & Natural\\
\midrule
$11$ & 3,135 & --- & ---\\
\addlinespace[2pt]
Copy & 3,399 & $+0.80\%$ & $+0.49\%$\\
Cue & 3,455 & $+0.84\%$ & $-1.59\%$\\
Plain & 3,551 & $+0.79\%$ & $-0.60\%$\\
\addlinespace[2pt]
$01$ (packed)$^\dagger$ & 3,457 & $+3.98\%$ & $+1.91\%$\\
\bottomrule
\end{tabular}
\end{table}

\sectionspace
Excluding calibration and padding, the per-request change in stack evaluations from $01$ to Plain is $4(L_{\rm Plain}-L_{01})-1$. In Table~\ref{tab:confirm} at 2.6B, Plain emits 3,004 fewer IDs on DROP (saving 28,400 evaluations) and 6,721 more on HotpotQA (adding 20,500). Under continuous batching on RTX~3090 with 1,024 of those HotpotQA requests, Plain emits 675 more IDs than packed $01$ yet adds only eight forward steps. With natural stops, the geometric mean queue completion time ratio (Plain over packed $01$) is $0.980$. Its 95\% interval $[0.960,1.002]$ includes one. With eight outputs, the ratio is $0.985$ with a 97.5\% interval of $[0.979,0.989]$ (Appendix~\ref{app:cost}).

\subsection{Exact chunked-prefill restarts}\label{sec:restarts}
Changing how chunk~B reads chunk~A can invalidate chunk~C. On three-chunk Ouro-1.4B inputs, copying chunk~C by its unchanged read indices corrupts 118 of 128 prefixes. Equation~\ref{eq:cut} restores exactness in 18,216 prefix layer calls, 9.3\% fewer than conservatively recomputing chunk~C whenever any projection in chunk~B lacks an equality guarantee (20,088 calls). Full recomputation takes 36,864 calls (Appendix~\ref{app:restart}).

\subsection{Suffix sharing after restoration}\label{sec:temporary}
To test the $K=2$ case of Theorem~\ref{thm:expiry}, we keep $11$'s prediction and switch only the penultimate pass~2 read at $P$ to $\mathrm{KV}_1$. Only the final projection of $\mathrm{KV}_2(P)$ changes. We expose that projection to all reads at $S$, then restore it before processing $y_2$. At $S$, the final projection of pass~2 precedes the affected read, and passes~3--4 retain no KV. This prevents any change to the stored state at $S$ and gives $k=w_1=1$. Across 2,048 DROP training questions per Ouro size, 2,914 of 2,950 cases triggered by an initial space also match on $y_2$. Independent runs agree on all 62 subsequent logit vectors in each of these cases. Without restoration, 111 replies diverge (Appendix~\ref{app:visibility}).

In a joint evaluation of three temporary writes on 128 prompts (natural stops, 2.6B, one RTX~3090), merging after two matching IDs cuts time from 99.82 seconds with sharing only on untriggered requests to 61.35 seconds (Appendix~\ref{app:visibility}).

\sectionspace
\subsection{Non-attention state in hybrid looped models}\label{sec:hybrid}
At $k=0$, Theorem~\ref{thm:expiry}'s attention-only assumption confines the effect of a final-layer read to the first prediction on a common history. We change that read at $P$ in Dory and Mini, then restore the source KV at $P-1$ (Appendix~\ref{app:native}). Both models change first-token logits on all 128 prompts with identical attention KV at and after $P$. All later Dory logits agree. On ordinary greedy histories, Mini's logits still differ at output~7 on 104 of 128 prompts (mean total variation distance $1.13\times 10^{-5}$, zero argmax flips) and agree at outputs~8--12.

\sectionspace
Mini caches inputs to two width-4 causal convolutions after the read. Each extends reach by three positions~\citep{fei2026treestack}, giving $1+3+3=7$. Restoring the attention-convolution input at $P$ moves the last discrepancy from output~7 to~4. Restoring both convolution inputs confines it to output~1. In Mini, the two convolution buffers therefore determine how much state a rollback must restore.

\sectionspace
\section{Related Work}\label{sec:related}
\paragraph{KV history in looped models.}
Ouro evaluates cross-pass KV sharing during prefill and decoding~\citep[Sec.~5.4.2]{ouro2025}, and subsequent schedules vary retained banks by stage or distance~\citep{zhu2026docount,zhou2026foldcache,qin2026loopexit}. SinkLoop aligns shallow KV and repairs selected positions~\citep{zhang2026sinkloop}, whereas U-Loop restores initial-pass KV during re-entry and shares the initial traversal across candidate schedules~\citep[Algorithm~1 and Appendix~F.2]{jiang2026uloop}. During training, Ragged KV scores candidate exits against a committed history~\citep[Appendix~C]{mishra2026ragged}, and RefractLoop analyzes mixed-depth loss while separating writing from recursive reading~\citep[Secs.~3--4]{watanabe2026refract}.

\paragraph{Write propagation and decoupled streams.}
Prior work tracks divergence from a decoder's own writes~\citep{kamovich2026history}, trains separate prediction and state streams~\citep{monea2026sps}, or adds reads or queries per step~\citep{langford2026pause,liu2026decodebranch}. Interventions swap the model writing the final row~\citep{loos2026patching}, exchange KV between incremental and one-shot runs at fixed logits~\citep{lorup2026stage}, or pair a sampled first token with different KV spans~\citep{yuan2026labels}. \citet[Sec.~3.1]{gong2026loopbehind} and \citet[Table~5]{xu2026cost} vary readout depth and historical write depth independently. We fix depth, prefix and incoming state and cross only the predictor's and writer's read banks at one position.

\paragraph{Computation reuse and restart points.}
Decoding algorithms recombine hypotheses with shared suffixes~\citep{zhang2018recombination}, distinguish greedy completions from future distributions~\citep{xu2022lattices} and merge matching trajectories~\citep{li2026distinctleaves,jeong2026specscale}. By Equation~\ref{eq:factor}, a matching first ID suffices for suffix sharing given a common prefix, write and reader. Partial recomputation methods track ancestry~\citep{chen2026cone}, resume at route mismatches~\citep{chen2026flex}, or find reuse cutoffs under adapter changes~\citep{cao2026reforge} and token edits~\citep[Theorems~3.1--3.2]{cao2026consistency}. We fix tokens and weights and characterize exact reuse as per-position reads change.

\paragraph{Versioned state in looped serving.}
Serving systems verify committed state alongside logits~\citep[Definition~1 and Appendix~A]{chen2026invarikv} and formalize KV aliasing and rollback~\citep{cho2026loopserve}. PassFlow~\citep[Sec.~6.1]{ding2026passflow} reports a third-token disagreement with ESP-InPlace and identifies a possible overwrite before attention in both implementations. Other designs reuse verified draft computations~\citep{fishman2026dory}, separate provisional from committed entries~\citep{xiao2026loopdive} and establish fixed-cache correctness while measuring stale-KV sensitivity~\citep[Theorem~2 and Table~18]{berghaus2026fastloop}. Our vLLM experiment isolates a single delayed store and measures its effect at the first consumer.

\sectionspace
\Needspace{10\baselineskip}
\section{Conclusion}\label{sec:conclusion}
Two common evaluation choices obscure the effect of a cache policy. Supplying every policy with the same prefix can reverse their ranking on MMLU-Pro. Scoring only the first token cannot distinguish policies that share a predictor but write different states. On cued DROP with Ouro-2.6B, separating the two roles of a read reveals opposing effects on answer accuracy that largely concern different questions.

A fixed KV offset estimated without the answer cue eliminates the extra pass. At 2.6B it improves on the split on new cued DROP and HotpotQA questions. On DROP, it reproduces fewer split replies than the offset estimated with the cue. At 1.4B on DROP, it trails both the split and ordinary two-bank inference.

Projection precedes attention. At the first differing read, two executions can therefore share the projection even as their hidden states diverge. When changed projections expire, this ordering bounds how far their effects can propagate. It also explains why a late store can alter logits while leaving the final KV rows byte-identical.

\clearpage
\paperstarbookmark{AI Disclosure Statement}
\section*{AI Disclosure Statement}
The authors used OpenAI Codex, Google Antigravity, and DeepSeek to assist with manuscript review. Codex and Antigravity also assisted with code, analysis, figures, and writing. The authors take responsibility for the work.

\bigskip
\paperstarbookmark{Impact Statement}
\section*{Impact Statement}
Reducing the memory per cached prefix can allow a GPU to serve more users concurrently. Additional passes consume energy and can increase the delay between streamed tokens. Two policies with the same memory budget and identical first-token logits can give different answers, so checking only the first prediction can miss errors.

\bigskip
\AddToHook{cmd/bibsection/before}{\paperstarbookmark{References}}
\bibliographystyle{unsrtnat}
\bibliography{references}
\sectionspace
\appendix
\counterwithin{table}{section}
\counterwithin{figure}{section}
\raggedbottom
\widowpenalty=10000
\clubpenalty=10000
\section{Evaluation and Policy Choice}\label{app:eval}

\subsection{Questions and generated answers}\label{app:questions}
\paragraph{DROP.}
The 9,536 development questions span 582 passage records with 579 distinct normalized texts. Two questions share an ID, so we index each question by passage and offset in source order. Removing IDs and normalized question texts used in earlier panels, including the 4,096-record study, leaves 2,891 questions. For the stricter subset, we require unique IDs and texts and exclude development passages that nearly duplicate a training passage. We compare sets of five-word shingles, excluding pairs with Jaccard similarity $\geq 0.50$ or overlap covering $\geq 0.80$ of the smaller set. This leaves 2,312 questions in 498 normalized passages. This procedure tests overlap with the DROP training split and earlier panels. Pretraining exposure remains unknown.

\paragraph{HotpotQA.}
Each prompt contains the ten titles and articles from the distractor split (revision \href{https://huggingface.co/datasets/hotpotqa/hotpot_qa/tree/1908d6afbbead072334abe2965f91bd2709910ab/distractor}{\texttt{1908d6af}}) in source order, without support labels. After normalizing Unicode, case and whitespace, we require unique questions across training and development. We exclude titles or bodies repeated within or across prompts or seen in an earlier 2,048-question panel. Of 1,285 eligible development prompts of at most 1,570 tokens, we take the first 1,280 in hash order to form complete batches. Entities may recur.

\paragraph{Four-bank reference.}
The four-bank $1234$ reference uses earlier evaluations on the same inputs. No such evaluation was available for uncued DROP. We verified that the common $11$ control agrees on per-question EM, F1, validity, cap status and length. Because four banks change both prefix construction and generation, Table~\ref{tab:fixed} excludes $1234$ from the paired contrasts.

\paragraph{Prompt and scoring.}
The system message is \texttt{You are a helpful assistant.} The prompt requests a number, date or exact span on DROP (vertical bars separate spans) and an exact answer or yes/no on HotpotQA. Both formats exclude explanations. The cue \texttt{Final answer:} (IDs $29288,2988,42$) follows the assistant newline, shifting the intervention position by three tokens.

To keep batch shapes fixed, we run pass~2 on the full prompt, process $P$ again from $h_1(P)$ and generate 64 greedy token IDs even after a stop. The split adds one pass at $P$. For scoring, we truncate at the first stop (ID 0 or 2), remove special tokens and trim whitespace. A valid reply has one nonempty line, no repeated answer label and nonempty spans, with exactly one span on HotpotQA. Malformed replies and those without a stop receive zero EM and F1. We use official scoring~\citep{dua2019drop,yang2018hotpotqa} with all DROP annotations. Grouping invalid replies into one parsed outcome can substantially reduce the number of differences. On uncued HotpotQA at 1.4B, $01$ and $11$ differ on 454 replies but only nine parsed outcomes.

\paragraph{Selection of the DROP example in Section~\ref{sec:intro}.}
After scoring, we identified 11 questions in the stricter subset with numeric primary annotations, an initial space under $11$, a change in correctness under $01$ and digit-only answers under $11,00,01$ and Copy. The first in archive order is \texttt{nfl\_2114}, question 10 (zero-based). All three annotations give 14. The output IDs are $(216,33,32,198,2)$ for $11$ and Copy and $(216,33,36,198,2)$ for $00$ and $01$. Serving $11$ and $01$ individually on RTX~3090 reproduces both sequences. Packed and separate execution agree on first-token logits and replies.

\paragraph{Overlap with ordinary policies.}
On cued DROP at 2.6B, the split solves 707 of the 840 questions solved by exactly one ordinary run. It also solves eight missed by both and misses one solved by both. An oracle with access to the labels could solve 3,575 questions by selecting between the two ordinary replies.

\subsection{The two-bank policy set}\label{app:choice}
Each policy is a tuple $(w,s,b,t)$ of strict-prefix schedule, generated-token schedule, writer bit and prediction schedule. We retain $\mathrm{KV}_1$ and $\mathrm{KV}_j$ for $j\in\{2,3,4\}$. Here $t$ denotes the full prediction schedule. For $j=2$, the predictor bit in Section~\ref{sec:last-token} is $\mathbf{1}\{t_2=2\}$. For example, \texttt{12-1222-0-1222} denotes split $01$.

The seven strict-prefix schedules $w$ from an earlier study are $11,12$ for $j=2$, $111,113,123$ for $j=3$ and $1114,1234$ for $j=4$. Digit $d$ at pass $r$ selects $\mathrm{KV}_d$ at earlier positions, even if we later overwrite that bank.

For each $w$, the reader $s$ on generated inputs and the predictor $t$ at $P$ both read $\mathrm{KV}_1$ through pass $j-1$ and either bank thereafter. At $P$, $b$ selects $\mathrm{KV}_1$ (0) or $\mathrm{KV}_j$ (1) for the pass-$j$ read that produces the stored write. There are $m=2^{5-j}$ choices of $t$ and, since $s$ must use both banks, $m-1$ choices of $s$.
\begin{itemize}
\item With $t=s$ and $b$ fixed by the $j$th read of $t$, there are $m-1$ choices per $w$ sharing one reader from $P$ onward.
\item With any $t$ and $b$ still fixed by that read, there are $m(m-1)$ choices with a single path at $P$.
\item Allowing either $b$ gives $2m(m-1)$ choices. Only $b\ne\mathbf{1}\{t_j=j\}$ requires repeating pass $j$.
\end{itemize}
Summing over the seven strict-prefix schedules gives 25, 152 and 304 policies. Of the 25, only 11 also use the same schedule on the strict prefix, $w=(s_1,\ldots,s_j)$ (7, 3 and 1 for $j=2,3,4$). The 1.4B winner among the 25 falls outside these 11. It uses \texttt{123-1133-1-1133}, which reads $\mathrm{KV}_2$ on pass~2 before $P$ and $\mathrm{KV}_1$ from $P$ onward. The two-bank comparisons in Table~\ref{tab:fixed} fix the strict-prefix schedule, retained bank indices and generated-token reader.

\paragraph{Selection.}
We compare two selection criteria on 768 cued DROP training questions, one new question per discovery passage. Reference loss sums the negative log probabilities of the forced reference tokens through the stop. At fixed $w$, Equation~\ref{eq:factor} separates the first-token loss indexed by $t$ from the suffix loss indexed by $(b,s)$. For each $(w,s)$, we fix $t_r=s_r$ for $r\ne j$ and run both choices $t_j\in\{1,j\}$ with $b=\mathbf{1}\{t_j=j\}$. These 50 ordinary paths cover every suffix loss and every admissible $t$, since setting $t_j$ to $j$ gives an admissible $s$.

Greedy EM requires generating answers. Within each question we group policies by $(w,s,b)$ and first token ID, excluding stops (Section~\ref{sec:choosing}). Padding at the original row indices gives 96,528 rows for 56,744 continuations at 2.6B. First-token logits and replies through stop or cap match independent runs of all 304 choices on two batches per size and of two ordinary choices on all questions. To break ties we prefer fewer prefix passes, no repeated pass, fixed $1222$, a single branch with $t=s$ and lexicographic $(w,s,b,t)$, in order. Omitting any single selection question preserves the chosen policy across every checkpoint, candidate family, and criterion.

\begin{table}[ht]\centering\small
\caption{\textbf{Policy selection on cued DROP training questions.} Each code specifies $(w,s,b,t)$. Selection EM and Dev.\ count exact matches on 768 training and 9,536 development questions, respectively. F1, Invalid and Cap refer to development. Cap counts invalid replies that failed to stop by 64 IDs. At 1.4B both criteria select the same policies.}\label{tab:select}
\setlength{\tabcolsep}{7pt}
\begin{tabular}{@{}lrlcrrrrr@{}}
\toprule
Ouro & Choices & Criterion & Policy & Selection EM & Dev. & F1 (\%) & Invalid & Cap\\
\midrule
1.4B & 25 & Both & \texttt{123-1133-1-1133} & 171 & 1,908 & 30.23 & 96 & 83\\
 & 152, 304 & Both & \texttt{123-1131-1-1133} & 198 & 2,251 & 26.25 & 62 & 53\\
\addlinespace
2.6B & 25 & Loss & \texttt{123-1133-1-1133} & 235 & 2,581 & 37.93 & 129 & 123\\
 & 152 & Loss & \texttt{123-1131-0-1113} & 245 & 2,711 & 32.44 & 124 & 89\\
 & 304 & Loss & \texttt{12-1221-0-1222} & 232 & 2,891 & 35.41 & 409 & 86\\
\addlinespace
 & 25 & EM & \texttt{12-1222-1-1222} & 283 & 3,122 & 41.38 & 227 & 120\\
 & 152 & EM & \texttt{12-1222-0-1122} & 287 & 3,188 & 39.02 & 391 & 196\\
 & 304 & EM & \texttt{12-1222-0-1222} & 311 & 3,449 & 42.19 & 304 & 141\\
\bottomrule
\end{tabular}
\end{table}

\paragraph{Effect of the selection criterion.}
We selected policies before scoring development replies (Table~\ref{tab:select}). Native $1234$ F1 is 35.10 at 1.4B and 38.39 at 2.6B. At 1.4B the larger families raise EM over the policy selected from 25 choices but lower F1. At 2.6B the two policies selected from 304 candidates agree on all 9,536 first-token IDs. They differ only in the bank read on pass~4 of generated inputs. Switching from $\mathrm{KV}_1$ to $\mathrm{KV}_2$ changes 4,505 replies. The EM-selected policy gains 810 and loses 252 ($+5.85$ percentage points $[4.57,7.23]$, $p=8.82\times10^{-69}$).

Relative to $11$ at 2.6B, the loss-selected policy reduces reference loss by 1.88 nats per development question $[1.64,2.12]$. It solves 231 fewer questions than $11$ and 558 fewer questions than the EM-selected policy. Refitting by loss on 768 uncued HotpotQA training questions reduces loss by 3.51 nats $[3.23,3.80]$ but solves 365 of 1,280 against 417 for $11$. Loss uses the first reference through its stop, whereas EM accepts all references. We adjust for 60 paired loss contrasts across tasks.

\subsection{Paired comparisons and implementation checks}\label{app:pairs}
\paragraph{Order of analyses and uncertainty.}
After a comparison on 2,048 DROP training questions from 715 passages, we fixed $1222$, both checkpoints, prompts, tasks and primary comparisons for development. Greedy EM selection followed reference-loss and prompt-format experiments. Our intervals condition on these choices. The studies share all 9,536 DROP questions.

We draw 200,000 paired bootstrap samples (seed 47). On DROP development we resample 579 normalized passages and divide the paired totals by the number of questions drawn. On HotpotQA we resample questions. The 44 contrasts in the family of Table~\ref{tab:fixed} comprise eleven per task and model size. For each prompt ending we compare $01$ with $11$, $00$ and Copy and make two conditional comparisons. The eleventh tests whether the $01-11$ difference depends on the ending. Figure~\ref{fig:overview} uses the same tail probability of $0.025/44$ for both planned single-role contrasts and the additional descriptive comparison $11-00$. The selection study adjusts separately for twelve comparisons.

\paragraph{Conditional rule.}
We apply $01$ only when $11$ starts with a standalone space (ID 216). We compare this rule with $11$ and with uniform random selection at the same expected rate among non-stop first token IDs. In each draw we recompute the expected random gain as that rate times the overall gain. On cued DROP at 2.6B, 7,035 triggers yield 3,434 correct replies overall. Without the cue neither model triggers on either task.

\paragraph{Further comparisons on DROP.}
On cued DROP at 2.6B, mean F1 is 41.38 for $11$, 39.02 for $00$ and 42.19 for $01$. Invalid replies rise from 227 for $11$ to 304 for $01$. When the ordinary first tokens differ, $01$ reproduces $11$ on 715 of 843 questions. Against the post hoc rule that chooses $00$ on first-token agreement and $11$ otherwise, the split gains eight and loses nine. Table~\ref{tab:paired} gives the paired counts for the individual controls.

\begin{table}[ht]\centering\small
\caption{\textbf{Questions gained and lost by $01$.} In each descriptive question-level comparison, $u/v$ gives gains/losses relative to the named policy and $p$ is the two-sided exact McNemar probability. The denominators are 9,536 for DROP and 1,280 for HotpotQA. Inference uses the adjusted intervals in Table~\ref{tab:fixed}.}\label{tab:paired}
\setlength{\tabcolsep}{6.5pt}
\begin{tabular}{@{}llcrrrrrr@{}}
\toprule
 & & &\multicolumn{2}{c}{Against $11$}&\multicolumn{2}{c}{Against $00$}&\multicolumn{2}{c}{Against Copy}\\
\cmidrule(lr){4-5}\cmidrule(lr){6-7}\cmidrule(l){8-9}
Task & Ouro & Cued? & $u/v$ & $p$ & $u/v$ & $p$ & $u/v$ & $p$\\\midrule
DROP & 2.6B & Yes & 420/93 & $1.25\times10^{-50}$ & 303/42 & $6.62\times10^{-50}$ & 235/180 & 0.00795\\
 & & No & 223/51 & $8.07\times10^{-27}$ & 309/226 & 0.000383 & 217/73 & $9.34\times10^{-18}$\\
 & 1.4B & Yes & 270/126 & $3.69\times10^{-13}$ & 362/9 & $1.42\times10^{-94}$ & 211/311 & $1.39\times10^{-5}$\\
 & & No & 62/57 & 0.714 & 187/388 & $3.54\times10^{-17}$ & 170/66 & $9.31\times10^{-12}$\\
\addlinespace
HotpotQA & 2.6B & Yes & 2/6 & 0.289 & 64/9 & $2.38\times10^{-11}$ & 11/8 & 0.648\\
 & & No & 11/3 & 0.0574 & 7/125 & $4.58\times10^{-29}$ & 18/8 & 0.0755\\
 & 1.4B & Yes & 2/3 & 1 & 108/2 & $9.41\times10^{-30}$ & 8/11 & 0.648\\
 & & No & 0/0 & 1 & 1/25 & $8.05\times10^{-7}$ & 0/0 & 1\\
\bottomrule
\end{tabular}
\end{table}

\sectionspace
\paragraph{Execution checks.}
Writing before prediction and delaying the alternate write until $y_1$ arrives yield identical first-token logits and all 64 token IDs for $00,01,10,11$ and Copy on 2,048 training questions at both sizes. On development questions we compare the conditional rule with fixed runs by repeating each worker's first and last batch per format in reverse order. We use the corresponding fixed replies elsewhere. For the three paths in Table~\ref{tab:first}, the fixed and selection studies agree on per-question EM, F1, validity, lengths and which replies coincide.

\paragraph{Separating the original write from its descendant.}
After observing the endpoints in Table~\ref{tab:fixed}, we specified the comparisons in Table~\ref{tab:paths} before scoring the intervention outputs. We retain the cued DROP batches of eight and greedy $1222$. The paths share $y_1$, $\mathrm{KV}_1$ and the prefix before $P$. After processing $y_1$, we independently select $y_2$, $\mathrm{KV}_2(S)$ and the version of $\mathrm{KV}_2(P)$ for subsequent reads from either $11$ or $01$. These three binary choices give eight combinations. We verify the stored rows and addresses before processing $y_2$.

\paragraph{Token and cache at the first disagreement.}
We separately exchange the first differing token ID and continue greedily on each original cache. A substituted stop ends the reply. Identical replies remain unchanged. A digit disagreement requires two different digits after one space and zero or more shared digits. All other pairs contribute zero to the digit contrast. Both interventions use the original $11$ and $01$ trajectories and the same passage draws. We adjust the simultaneous 95\% intervals separately for eight row comparisons and sixteen ID and cache comparisons across both sizes.

The write and token interventions decompose the same EM difference. Each decomposition depends on the order of substitution. At 2.6B, changing the first differing ID before the cache gives $301+26=327$ net correct answers. Changing the cache first gives $13+314=327$. Of the 301 net gains on the $11$ cache, 41 occur at $y_2$ (722 pairs) and 260 later (1,400 pairs).

In 744 pairs one ID is a newline and neither is a stop. Changing the ID on the $11$ cache gains 264 and loses 12 in this group. We predicted positive effects of exchanging digits on both caches. Across the 742 digit disagreements at 2.6B, the exchange gains 44 net answers on the $11$ cache and 62 on the $01$ cache. Only the latter contrast has an adjusted interval excluding zero.

\begin{table}[ht]\centering\small
\caption{\textbf{Effects of transferring a write or a token.} Wins and losses count changes in whole-answer correctness on cued DROP. We compare the component from $01$ against its counterpart from $11$, holding the listed inputs fixed. The $P$ versus $S$ rows compare replacing only $P$ with replacing only $S$ in $11$ at fixed $y_2$. EM differences use all 9,536 questions. Non-digit cases contribute zero in the last block. Intervals are in percentage points.}\label{tab:paths}
\setlength{\tabcolsep}{2.2pt}
\begin{tabular*}{\linewidth}{@{}l@{\extracolsep{\fill}}lrrr@{\hspace{2.5pt}}lrrr@{\hspace{2.5pt}}l@{}}
\toprule
& & \multicolumn{4}{c}{Ouro-2.6B} & \multicolumn{4}{c}{Ouro-1.4B}\\
\cmidrule(lr){3-6}\cmidrule(l){7-10}
Change & Held fixed & Wins & Losses & \multicolumn{2}{c}{EM difference} & Wins & Losses & \multicolumn{2}{c}{EM difference}\\\midrule
\multicolumn{10}{@{}l}{\emph{After processing the first output}}\\
$S$ write & $y_2,P$ from $11$ & 54 & 38 & $+0.17$ & $[-0.11,0.46]$ & 44 & 26 & $+0.19$ & $[-0.06,0.46]$\\
$S$ write & $y_2,P$ from $01$ & 50 & 24 & $+0.27$ & $[0.00,0.58]$ & 34 & 32 & $+0.02$ & $[-0.21,0.26]$\\
$P$ alone vs.\ $S$ alone & $y_2$ from $11$ & 258 & 29 & $+2.40$ & $[1.79,3.10]$ & 189 & 31 & $+1.66$ & $[1.16,2.20]$\\
$P$ alone vs.\ $S$ alone & $y_2$ from $01$ & 269 & 28 & $+2.53$ & $[1.90,3.25]$ & 186 & 32 & $+1.61$ & $[1.13,2.14]$\\
\addlinespace[3pt]
\multicolumn{10}{@{}l}{\emph{At the first disagreement}}\\
ID & $11$ cache & 394 & 93 & $+3.16$ & $[2.23,4.17]$ & 255 & 127 & $+1.34$ & $[0.60,2.12]$\\
ID & $01$ cache & 418 & 104 & $+3.29$ & $[2.32,4.36]$ & 270 & 141 & $+1.35$ & $[0.61,2.14]$\\
Cache & $11$ ID & 15 & 2 & $+0.14$ & $[0.01,0.28]$ & 17 & 2 & $+0.16$ & $[0.01,0.32]$\\
Cache & $01$ ID & 28 & 2 & $+0.27$ & $[0.07,0.53]$ & 17 & 1 & $+0.17$ & $[0.05,0.31]$\\
\addlinespace[3pt]
\multicolumn{10}{@{}l}{\emph{Contribution from digit disagreements}}\\
ID & $11$ cache & 111 & 67 & $+0.46$ & $[-0.03,0.96]$ & 52 & 89 & $-0.39$ & $[-0.81,0.01]$\\
ID & $01$ cache & 136 & 74 & $+0.65$ & $[0.10,1.23]$ & 67 & 100 & $-0.35$ & $[-0.80,0.09]$\\
Cache & $11$ ID & 10 & 1 & $+0.09$ & $[0.00,0.21]$ & 14 & 2 & $+0.13$ & $[-0.01,0.28]$\\
Cache & $01$ ID & 28 & 1 & $+0.28$ & $[0.09,0.54]$ & 17 & 1 & $+0.17$ & $[0.05,0.31]$\\
\bottomrule
\end{tabular*}
\end{table}

\sectionspace
\subsection{Calibration and evaluation of fixed KV offsets}\label{app:offset}
For each task, MeanKV estimates the offset from 256 calibration prompts matching the evaluated request's ending (Section~\ref{sec:mean}). It coincides with Cue on cued requests and Plain on uncued requests. We add the offset in FP32, round to BF16 and rotate the keys. MeanV modifies only the values, while CopyV substitutes the values from $\mathrm{KV}_1(P)$. Each edit preserves the first-token logits of $11$. We check every stored row and compare $01$ with a second implementation through 64 IDs.

\begin{table}[ht]\centering\small
\caption{\textbf{The split and MeanKV attain similar EM with different replies.} Ouro-2.6B exact matches on the same 9,536 DROP questions and 5,888 separate HotpotQA training questions. A reply counts as changed if $01$ and MeanKV differ through the first stop or cap. The last column gives the EM difference and interval in percentage points.}\label{tab:offset}
\setlength{\tabcolsep}{2pt}
\begin{tabular*}{\linewidth}{@{}l@{\extracolsep{\fill}}lrrrrrrrrc@{}}
\toprule
Task & Cued? & $11$ & $00$ & Copy & CopyV & MeanV & MeanKV & $01$ & Changed replies & $01-\text{MeanKV}$\\
\midrule
DROP & Yes & 3,122 & 3,188 & 3,394 & 3,413 & 3,377 & 3,445 & 3,449 & 1,028 & $0.04\ [-0.43,0.52]$\\
 & No & 2,645 & 2,734 & 2,673 & 2,780 & 2,778 & 2,808 & 2,817 & 1,146 & $0.09\ [-0.23,0.42]$\\
\addlinespace
HotpotQA & Yes & 3,071 & 2,752 & 3,053 & 3,071 & 3,076 & 3,092 & 3,070 & 412 & $-0.37\ [-0.78,0.02]$\\
 & No & 2,796 & 3,270 & 2,770 & 2,776 & 2,801 & 2,810 & 2,806 & 483 & $-0.07\ [-0.42,0.27]$\\
\bottomrule
\end{tabular*}
\end{table}

The 5,888 HotpotQA questions in Table~\ref{tab:offset} share no normalized article title or body with development, calibration or earlier prompt studies. Per task we adjust 200,000 paired draws over 18 contrasts of $01$ with six alternatives at each ending and across both. Every interval against MeanKV spans zero.

The BeNice! control~\citep[Appendix~E]{prairie2026benice} adds a projected mean error to attention output at every decoding step. Our offset modifies the stored KV at a single prompt position.

\paragraph{Sensitivity to the calibration prompt.}
We varied either the task or the ending of the 256 calibration prompts while keeping test requests fixed. Agreement denotes an exact match to the split's reply through stop or cap. The difference in agreement rates (task change minus ending change) is $-6.85$ percentage points on cued DROP and $+2.24$ on uncued DROP. The cued result motivated the accuracy comparison with Plain.

On cued DROP in Table~\ref{tab:offset}, Plain gains 191 and loses 86 against the split ($+1.10$ points $[0.43,1.78]$). On cued HotpotQA it gains 72 and loses 21 ($+0.87$ $[0.34,1.44]$). On uncued requests, matching versus changing the calibration ending gives 2,808 versus 2,803 correct on DROP and 2,810 versus 2,807 on HotpotQA. The 64 follow-up contrasts cover four offsets against $11$ and $01$, plus four calibration contrasts each for agreement and EM, per task and ending.

\paragraph{Evaluation on new questions.}
We reserved evaluation questions from the training files, excluding earlier questions and calibration passages. Earlier studies used other questions on 3,485 of the 3,486 DROP passages, covering 16,377 of the 16,384 new questions. All $6{,}384\times10$ HotpotQA articles are distinct within the new panel. Both supporting articles per question are new, while at least one distractor per question recurs from earlier work. We use support labels only for overlap checks.

\sectionspace
We predicted that Plain would improve on $11$, $01$ and Cue on each task at 2.6B (Table~\ref{tab:confirm}). Within each task and checkpoint, these four policies share the same requests, first-token logits and subsequent read schedules. Removing three cue IDs from the calibration prompts shifts the position at which we estimate the offset. We draw 200,000 paired samples by DROP passage or HotpotQA question. With the broader adjustment covering 1.4B and other controls (76 contrasts), the 2.6B HotpotQA gain over Cue has interval $[-0.08,0.86]$. The other five lower bounds remain positive. At 1.4B Plain minus $11$ gives $-0.51$ points $[-0.87,-0.15]$ on DROP and $+0.11$ $[-0.16,0.39]$ on HotpotQA.

\begin{table}[ht]\centering\footnotesize
\caption{\textbf{Controls on the new questions.} Counts are exact matches on 16,384 DROP and 6,384 HotpotQA questions. K and V apply only the key or value component of Plain, respectively. Cue B and Plain B use a second, disjoint set of 256 calibration prompts. Only the last column removes the cue from the evaluated request.}\label{tab:variants}
\setlength{\tabcolsep}{1.5pt}
\begin{tabular*}{\linewidth}{@{}l@{\extracolsep{\fill}}lrrrrrrrrrrrr@{}}
\toprule
 & & \multicolumn{1}{c}{Native} & \multicolumn{4}{c}{Two-bank reads} & \multicolumn{2}{c}{Offsets} & \multicolumn{2}{c}{Component} & \multicolumn{2}{c}{Calib.\ B} & \multicolumn{1}{c}{Uncued}\\
\cmidrule(lr){3-3}\cmidrule(lr){4-7}\cmidrule(lr){8-9}\cmidrule(lr){10-11}\cmidrule(lr){12-13}\cmidrule(l){14-14}
Task & Ouro & $1234$ & $11$ & $00$ & Copy & $01$ & Cue & Plain & K & V & Cue B & Plain B & $00$ no cue\\
\midrule
DROP & 2.6B & 4,355 & 5,412 & 5,736 & 5,801 & 6,021 & 6,021 & 6,125 & 5,587 & 6,070 & 5,991 & 6,128 & 4,675\\
 & 1.4B & 4,143 & 3,530 & 3,139 & 3,865 & 3,707 & 3,719 & 3,447 & 3,408 & 3,528 & 3,748 & 3,452 & 2,979\\
\addlinespace
HotpotQA & 2.6B & 3,599 & 3,319 & 2,990 & 3,307 & 3,331 & 3,341 & 3,366 & 3,337 & 3,360 & 3,329 & 3,364 & 3,540\\
 & 1.4B & 2,821 & 1,768 & 901 & 1,802 & 1,762 & 1,766 & 1,775 & 1,768 & 1,774 & 1,762 & 1,770 & 262\\
\bottomrule
\end{tabular*}
\end{table}

\begin{table}[ht]\centering\small
\caption{\textbf{Paired accuracy changes with Plain at 2.6B.} We evaluate 16,384 DROP and 6,384 HotpotQA questions. F1 is in percent. Capped replies are a subset of Invalid. Wins and losses count changes in correctness for Plain relative to the named policy. Changed replies differ through the first stop or cap. The last columns restrict the comparison to pairs of valid answers, a subset that depends on both policies.}\label{tab:newpairs}
\setlength{\tabcolsep}{7.5pt}
\begin{tabular}{@{}llrrrrrrr@{}}
\toprule
 & & & & & \multicolumn{2}{c}{All questions} & \multicolumn{2}{c}{Both valid}\\
\cmidrule(lr){6-7}\cmidrule(l){8-9}
Task & Policy & F1 & Invalid & Capped & Wins/losses & Changed replies & Pairs & Net gain\\
\midrule
DROP & $11$ & 42.57 & 342 & 226 & 865/152 & 3,816 & 15,840 & 709\\
 & $01$ & 43.80 & 505 & 289 & 326/222 & 2,692 & 15,790 & 103\\
 & Cue & 43.82 & 507 & 258 & 278/174 & 2,284 & 15,808 & 104\\
 & Plain & 44.39 & 479 & 240 & --- & --- & --- & ---\\
\addlinespace
HotpotQA & $11$ & 59.56 & 717 & 37 & 67/20 & 864 & 5,623 & 16\\
 & $01$ & 59.98 & 611 & 70 & 62/27 & 686 & 5,709 & 18\\
 & Cue & 60.28 & 573 & 63 & 51/26 & 579 & 5,758 & 8\\
 & Plain & 60.61 & 449 & 116 & --- & --- & --- & ---\\
\bottomrule
\end{tabular}
\end{table}

\paragraph{Separate effects of keys and values.}
At 2.6B on DROP, values alone gain 658 over $11$, keys 175 and both 713 (Table~\ref{tab:variants}). Keys add 55 over values ($+0.34$ points $[-0.03,0.71]$). The interaction is $-120$ ($-0.73$ $[-1.29,-0.19]$). Keys add six on HotpotQA ($+0.09$ $[-0.22,0.42]$). At 1.4B on DROP keys alone lose 122 and values alone lose two.

With keys from $11$, replacing Cue's value offset with Plain's gains 175 answers on DROP at 2.6B ($+1.07$ points $[0.62,1.55]$) and loses 339 at 1.4B ($-2.07$ $[-2.61,-1.54]$). On HotpotQA at 2.6B the same substitution gains 20 ($+0.31$ $[-0.09,0.75]$).

At 2.6B on DROP, Cue and $01$ each solve 6,021 questions. Their sets of correct answers differ, which explains the different paired intervals against Plain in Table~\ref{tab:confirm}. Pairs valid under both Plain and Cue account for all 104 net gains on DROP and eight of 25 on HotpotQA (Table~\ref{tab:newpairs}). Plain B exceeds Cue B by 137 and 35 correct answers on DROP and HotpotQA, respectively. Plain exceeds Copy by $+1.98$ points $[1.31,2.65]$ and $+0.92$ $[0.28,1.58]$, though Copy has higher HotpotQA F1 (61.21 versus 60.61). The 76 contrasts cover Plain against 16 alternatives per task and size (including CopyV and uncued $11$, $01$ and $1234$), Plain B against Cue B, the two value offsets and the interaction of keys and values.

\sectionspace
\paragraph{Answer format and digit choice.}
For valid single-span answers, we extract a leading numeral if it is followed by whitespace and nondigit text, a percent or degree sign with no later digits, or terminal punctuation. We retain signs, commas and decimals and leave all other answers, failures and caps unchanged. This procedure can discard magnitude qualifiers such as \emph{million}. After official rescoring on 16,384 DROP questions, Plain at 2.6B gains $2.07$ points $[1.53,2.63]$ over $11$ and $0.43$ $[-0.04,0.91]$ over $01$. This post hoc analysis covers 120 contrasts (40 pairs before and after extraction and the changes in their gaps).

We reuse the offsets and decoding rule on 11,551 further questions from 1,686 of these training passages. We adjust separately for six predicted signs and 86 secondary contrasts (200,000 passage draws, seed 47). After extraction at 2.6B, Plain and $01$ gain 185 and 151 over $11$ ($[1.12,2.10]$ and $[0.83,1.80]$ points). Plain gains 34 over $01$ when both use extraction $[-0.25,0.83]$ but trails $11$ by 59 when only $11$ uses extraction $[-1.62,0.57]$.

When replacing only Cue values with Plain values, we predicted a loss at 1.4B and a gain at 2.6B before extraction, then gains at both sizes. At 1.4B the net changes before and after extraction are $-170,+59$ ($[-1.91,-1.05]$, $[0.17,0.86]$). At 2.6B they are $+87,+30$ ($[0.36,1.15]$, $[-0.10,0.61]$). Only the last interval includes zero.

At 2.6B, the first differing token IDs under $11$ and $01$ are both digits on 932 of these 11,551 questions (727 on the first digit and 205 later). The split gains 186 and loses 83. In the 326 pairs of valid, digit-only answers, it gains 84 and loses 62, contributing $0.19$ points $[-0.16,0.54]$ over all questions. We adjust jointly for 64 intervals, one with and one without the restriction for each of 32 contrasts. These post hoc counts condition on both outputs.

\paragraph{Digit choice under constrained decoding.}
We specified two tests after the extraction analysis and before generation. On the 16,384 DROP prompts of Table~\ref{tab:confirm}, we force a space and greedily select five tokens from the ten digit IDs without supplying the answer or its length. For canonical one- to five-digit unsigned integers in DROP's number field, we score the prefix of the reference length, ignoring units, stopping and extra digits. We compare with saved free responses, verifying identical first-token logits and stored rows for each writer across decoding rules.

We evaluate all 1,000 SVAMP stories~\citep{patel2021svamp} with the DROP template, cue and offsets. All stories differ from the DROP passages. Selection and calibration use no SVAMP labels. Free responses must stop within 64 IDs and contain one number after trimming whitespace. Signs, decimals and grouped commas are allowed. The digit test covers integers from 0 to 99,999. We resample DROP passages. For SVAMP we resample groups of stories with identical bodies after replacing digit runs with a common symbol (652 groups, 644 on the 986 eligible items). At each size we report simultaneous 95\% intervals with a Bonferroni correction for nine contrasts, comparing $01$ and Plain to $11$ and Plain to $01$ on both digit tests and on free SVAMP answers (200,000 draws, seed 47).

On the 8,914 eligible DROP questions from 3,002 passages, $11$, $01$ and Plain at 2.6B give 3,473, 4,014 and 4,092 correct free replies. With digits alone they match 4,184, 4,288 and 4,355 reference prefixes. Plain gains 307 and loses 136 against $11$ ($+1.92$ points $[1.28,2.58]$) and gains 178 and loses 111 against $01$ ($+0.75$ $[0.22,1.28]$). At 1.4B the counts are 2,099, 2,301 and 2,024 for free generation and 3,404, 3,337 and 3,449 for digit prefixes. The split gains 202 free-response matches over $11$ but loses 67 digit prefixes ($-0.75$ $[-1.37,-0.14]$).

\paragraph{Transfer to arithmetic stories.} On SVAMP at 2.6B, $11$, $01$ and Plain solve 610, 602 and 641 questions. Plain gains 39 and loses eight against $11$ ($+3.10$ points $[1.27,5.12]$) and gains 47 and loses eight against $01$ ($+3.90$ $[1.93,6.05]$). $11$, $01$ and Plain return 882, 894 and 963 bare numbers, respectively. In 879 pairs of bare numbers, Plain gains eight and loses seven against $11$ (post hoc). On 986 eligible integers, digit-prefix counts are 658, 658 and 668. Both adjusted intervals for Plain's gains include zero. At 1.4B the counts are 353, 330 and 295 for free generation and 556, 536 and 557 for digit prefixes. Plain trails $11$ in free generation ($-5.80$ $[-8.29,-3.51]$). Among 551 pairs of bare numbers it gains three and loses seven.

Exactly one response is a bare number in 87 Plain--$11$ pairs at 2.6B and 104 at 1.4B. We inspected 185 distinct rejected strings with method, reference and paired reply masked, then defined a counting rule. In 37 and 78 pairs, the rejected string gives the same integer followed by words and an optional period. These pairs contribute $+23$ and $-54$ to the net differences of $+31$ and $-58$. This post hoc rule tests numerical agreement only.

\sectionspace
\paragraph{Effects of early and subsequent value reads.}
With the keys from $11$ fixed, we choose the Cue or Plain value offset at $P$ independently for reads at $S$ and for all subsequent reads. At 1.4B, 10,638 pairs remain active after two matching token IDs. With Cue on later reads, switching from Cue to Plain at $S$ changes 570 of these replies and correctness in 46 cases. With Plain on later reads, 548 replies change. Across all 11,551 questions the net gains are zero and one, respectively. Switching only the later reads to Plain costs 171 and 170 correct answers for the two initial choices. At 2.6B the corresponding early gains are 25 and 24, and the later gains are 63 and 62. At both sizes only the later changes have adjusted intervals excluding zero.

\subsection{Write interventions with all banks retained}\label{app:complete}
In ARLoop, Dory and Mini, $01$ combines the ordinary first-token predictor with an alternate write at $P$ while retaining all banks. The intervention targets pass~3 in ARLoop and the final recurrent pass in Dory and Mini.

\paragraph{ARLoop.}
ARLoop-1.2B~\citep{yao2026arloop} keeps three banks. We intervene only on pass~3 at $P$, where each bit selects $\mathrm{KV}_1$ for 0 or $\mathrm{KV}_3$ for 1. We process $P$ separately in eager BF16 vLLM 0.12.0 on RTX~3090s, batching eight prompts by length and excluding one padding duplicate. Relative to processing $P$ separately, whole-prompt execution changes 322 native replies. Among the 869 that agree, changing the write at fixed layout changes 300 replies and 86 parsed answers.

On 1,191 previously studied GSM8K questions~\citep{cobbe2021gsm8k} with five worked examples, $01$ changes 529 replies at identical first-token logits. It solves 736 against 743 for $11$ (40 gains, 47 losses, $-0.59$ points $[-2.77,1.51]$, 200,000 paired question draws, seed 47, eight comparisons). The unadjusted two-sided exact McNemar probability is 0.520. On 768 training questions reference loss selects $11$ among ordinary paths and $01$ with separate roles. Generation ends at the next question delimiter, ID 0 or the 768-token cap. We score the first number after \emph{the answer is}, falling back to the four-hash marker. Missing answers score zero. For $11$ and $01$, 1,105 and 1,110 replies give explicit answers and 15 and 17 reach the cap.

\paragraph{Dory and Inkling.}
We evaluate Dory and Mini on the same 2,093 questions from the stricter DROP subset. These are the questions that fit within 512 tokens under both chat templates (Appendix~\ref{app:native}). At every layer of the last recurrent pass at $P$, the alternate read uses first-pass attention KV for earlier positions. Policy $01$ pairs the ordinary prediction with the entire alternate state written at $P$, including downstream layers and any convolution history. All earlier rows stay intact for generation. Eight lanes cover both ordinary and both crossed choices, two partial exchanges and two duplicates. We check all first-token logits and stored rows, repeating shard endpoints in reverse order and with all lanes native. Generation ends at the first stop ID or 64 outputs.

For cued Dory, $01$ changes 830 replies and solves 506 questions against 498 for $11$ (82 gains and 74 losses, $+0.38$ points $[-1.60,2.42]$). With no cue the counts are 444 and 458. We resample the 445 passages, correcting over 24 comparisons of replies, parsed outcomes and EM for $01$ against each ordinary path, under both endings and models.

\paragraph{Fixed corrections on Dory.}
Of the 16,384 DROP training questions in Table~\ref{tab:confirm}, 16,163 fit the shortest attention window of 1,024 IDs including 64 reserved outputs. All requests retain the answer cue and all KV banks. On 256 unlabeled prompts from disjoint passages we estimate offsets for 20 second-pass and eight downstream layers before key rotation and normalization. Plain solves 4,637 questions against 4,714 for $11$, 4,716 for $01$ and 4,670 for Cue. In that order, the three planned differences have intervals $[-0.69,-0.27]$, $[-1.08,0.10]$ and $[-0.69,0.28]$ points (3,430 passages). Of 5,685 replies changed by $01$ against $11$, 648 turn correct and 646 turn incorrect ($[-0.66,0.69]$ points after adjustment for twelve comparisons).

\paragraph{Recurrent and output writes.}
Holding the $11$ prediction fixed, we exchange either the final recurrent writes at $P$ or the downstream output writes. Among the 830 cued Dory development replies changed by $01$, only the recurrent exchange reproduces the $01$ reply through stop or cap in 637 cases, only the output exchange in 19, both in 56 and neither in 118. In the \emph{both} group each partial exchange independently reproduces the full reply. For Mini the counts are 374, 7, 48 and 61 of 490.

\sectionspace
\paragraph{Repeated answers across text blocks.}
For Mini we prefill the text header and \texttt{Final answer:}. We pass the saved IDs through the nonstreaming vLLM parser at revision \texttt{04eaaa35}. On all 3,912 stopped replies from $11$ and $01$, the visible text matches decoding after removing special IDs. The 274 capped replies still score zero. Of 587 two-message replies from $11$, 581 repeat the same text. For $01$ the counts fall to 408 and 404.

Scoring the full visible reply gives $837-792=45$ more correct answers for $01$ ($+2.15$ points $[0.37,3.97]$). Scoring only the first complete text recovers 260 correct answers for $11$ and 180 for $01$, losing none. Repeated answers account for 439 of these 440 recoveries. The first-text rule reverses the EM difference to $1{,}017-1{,}052=-35$ ($-1.67$ points $[-3.36,-0.19]$). Taking the last text gives $-34$. Without the text header and cue, all 2,093 ordinary replies enter a thinking channel and 2,066 reach the cap.

This post hoc analysis adjusts over 36 comparisons, crossing first text, last text or stopping at the first text boundary with two endings, two baselines and changes in parsed answer, EM and F1. On the fixed Ouro panels of Table~\ref{tab:fixed}, none of the 128,034 stopped outputs with the cue and 95 of 111,108 without it contain a special ID before the stop. None of those 95 is correct. We find no such IDs in the 21,768 stopped Dory outputs on the shorter development panel. Counts include all six choices, including the conditional rule for Ouro.

\paragraph{Prespecified test with a fixed text header.}
On one question per DROP training passage (2,048 total), we fixed Mini's text header and varied the three cue IDs. We prespecified scoring the first complete text with a model stop. Six planned Dory comparisons were excluded before execution. We resample questions and retain the original 20-comparison correction for the 14 measured contrasts.

With the cue, $01$ reduces replies with multiple text blocks from 601 to 401 relative to $11$. It loses 41 exact matches on the first text ($945-986$, $-2.00$ points $[-3.56,-0.49]$) but gains 67 on the joined reply ($822-755$, $+3.27$ points $[1.42,5.18]$). The two estimates differ by $5.27$ points $[3.56,7.08]$. Scoring only the first text recovers 231 and 123 correct answers for $11$ and $01$, respectively. Of these 354 recoveries, 353 involve a repeated answer. Without the cue only three replies from $11$ and one from $01$ have multiple blocks. Under both scoring rules, $01$ gives $972-958=14$ more correct answers ($+0.68$ points $[-0.44,1.86]$).

In three of 7,812 stopped replies, the vLLM parser hides reasoning between two text blocks. Rescoring its visible text changes F1 in those three cases and leaves every exact match unchanged.

\subsection{Prefix construction and policy rankings}\label{app:ranking}
We hold each reader fixed at the last prompt position $P$ and vary how we construct its strict prefix (Section~\ref{sec:policies}). In the \emph{Native} condition both policies read banks from $1234$. For $1222$ these coincide with its own writes. For $1133$ we distinguish two changes.

In the \emph{Local} condition, pass~2 reads $\mathrm{KV}_1$ at each prefix position and pass~3 still reads native $\mathrm{KV}_3$ at earlier positions. Only $P$ reads the resulting pass~3 writes. In the \emph{Own} condition, each prefix position also reads its predecessors' revised writes, allowing changes to propagate.

\begin{table}[ht]\centering\small
\caption{\textbf{Building each prefix with its own policy reverses all four rankings.} Accuracy in percent on 1,280 MMLU-Pro questions with ten option orders per question. Merged scores a space and letter as one token. Split scores a bare letter after a supplied space. The last two columns give differences in percentage points (pp) with simultaneous 95\% intervals, computed before rounding. Each reader stays fixed as its prefix changes.}\label{tab:prefix}
\setlength{\tabcolsep}{6.5pt}
\begin{tabular}{@{}llrrrrcc@{}}
\toprule
& & &\multicolumn{3}{c}{Prefix for $1133$}&\multicolumn{2}{c}{$1133-1222$ (pp)}\\
\cmidrule(lr){4-6}\cmidrule(l){7-8}
Ouro & Letter & $1222$ & Native & Local & Own & Native & Own\\
\midrule
1.4B & Merged & 30.56 & 34.94 & 27.46 & 22.52 & $+4.38\ [3.13,5.64]$ & $-8.04\ [-9.52,-6.61]$\\
1.4B & Split & 28.88 & 33.87 & 29.21 & 22.88 & $+4.98\ [3.67,6.30]$ & $-6.01\ [-7.38,-4.72]$\\
\addlinespace
2.6B & Merged & 35.52 & 41.26 & 35.38 & 32.60 & $+5.74\ [4.34,7.12]$ & $-2.91\ [-4.38,-1.45]$\\
2.6B & Split & 26.91 & 31.41 & 32.05 & 24.62 & $+4.50\ [3.06,5.94]$ & $-2.30\ [-3.62,-0.98]$\\
\bottomrule
\end{tabular}
\end{table}

At 1.4B with merged letters, the local change alone reverses the ranking. At 2.6B with split letters, $1133$ still leads by 5.14 points $[3.77,6.57]$ after the local change. Propagating the revised writes reduces its accuracy by 7.44 points $[6.01,8.90]$, reversing the ranking before generation begins.

We use ten-option MMLU-Pro~\citep{wang2024mmlupro} questions in six STEM subjects, excluding questions that refer to option order. Ten cyclic permutations place the correct content at every letter. The prompt ends at the colon in \texttt{Answer:} for merged letters and at the following space for split letters. We choose the letter with the highest logit, breaking ties in display order, then average accuracy within each question.

We resample whole questions 50,000 times, adjusting for 24 endpoint contrasts and 20 in the follow-up with Local. Under the original option order alone, both own-prefix comparisons at 2.6B are inconclusive. We also measure the logit of the correct letter minus the mean logit of the other nine letters. With split letters at 2.6B and each policy building its own prefix, this gap averaged over orders and questions favors $1133$ despite its lower accuracy.

\section{Proofs of the Reuse Rules}\label{app:proof}

\subsection{Projections and complete states}\label{app:copy}
\paragraph{Relation to the earlier dense case.}
  Theorem~\ref{thm:copy} extends the dense, position-independent schedules of \href{https://arxiv.org/pdf/2612.41143v1\#page=35}{arXiv:2612.41143v1, Proposition~7} to position-dependent sources and different masks. The two attention averages can therefore have different denominators.
\begin{proof}[Proof of Theorem~\ref{thm:copy}]
We induct on positions $i$ and then on updates $j$. Before $f_i$, every visible predecessor has the same source index in both graphs, at most that predecessor's cutoff. Thus every visible past KV pair agrees. Identical inputs to the local update give identical projections and states. At $j=f_i\le M$ the input still agrees, so the projection agrees. If $f_i=M+1$ even the terminal state agrees.

For the converse, we construct a single decoder and input that simultaneously separate every projection and state beyond their respective cutoffs. The decoder has one tied attention head with zero queries and keys, and a zero MLP. At position $i$ the initial state is $(\delta,b_i)$. Each update leaves $b_i$ fixed and adds the mean of the visible values, including self, to the first coordinate. The value is the first coordinate after RMS normalization. At $\delta=0$ all first coordinates remain zero. The slope of the value map with respect to the first coordinate there is
\[
 \lambda_i=(b_i^2/2+\epsilon)^{-1/2},\qquad \epsilon>0.
\]
The normalization parameters are shared across positions. Only the input vectors, common to both graphs, vary with position. Their coordinates $b_i$ let the slopes vary independently over an open box.

In the first read graph, let $z_{i,j}$ be the derivative with respect to $\delta$ at zero of the first coordinate after update $j$. For fixed $i$, set $x=\lambda_i$ and let $\mathcal{V}_{ij}=\{v<i:p_{ijv}>0\}$ denote the set of visible predecessors. With $n_j=1+|\mathcal{V}_{ij}|$ including self, differentiation gives
\[
 A_j=\sum_{v\in\mathcal{V}_{ij}}\lambda_v z_{v,p_{ijv}-1},\qquad
 z_{i,0}=1,\qquad
 z_{i,j}=(1+x/n_j)z_{i,j-1}+A_j/n_j.
\]
Since $A_j$ depends only on earlier positions, it is independent of $x$. The leading coefficient of $z_{i,j}$ as a polynomial in $x$ is $\prod_{r=1}^j n_r^{-1}$, so its degree is exactly $j$. Primed quantities refer to the second read graph.

We prove by induction on $i$ that the state derivatives differ as polynomials from the first mismatch onward. For $u=f_i\le M$, let $v$ be the largest predecessor witnessing $B_{iu}$ in Equation~\ref{eq:cut}. Contributions from larger predecessors cancel in $A_u-A'_u$ by sufficiency. A present source of index $p$ contributes $\lambda_v z_{v,p-1}$, a polynomial of degree $p$ in $\lambda_v$. An absent source contributes zero, and distinct positive indices give distinct degrees. For equal indices $p>f_v$, the polynomials differ by induction because $p-1\ge f_v$. In all three cases the nonzero difference has a factor $\lambda_v$. Contributions from smaller predecessors are independent of $\lambda_v$ and cannot cancel it. Hence $A_u-A'_u$ is nonzero.

The two masks may give different denominators at and after $u$. Define $D_0(x)=1$ and $D_m(x)=\prod_{r=1}^{m}(1+x/n_r)$. Dividing the recurrence by this product and summing gives
\[
 \frac{z_{i,m}}{D_m(x)}
 =1+\sum_{j=1}^m \frac{A_j}{(x+n_j)D_{j-1}(x)}.
\]
Suppose $z_{i,m}=z'_{i,m}$ as polynomials for some $m\ge u$. Setting all past slopes to zero makes every $A_j$ and $A'_j$ vanish, giving $D_m=D'_m$. This formal substitution need not correspond to attainable slopes.

Restoring the past slopes as indeterminates, we can cancel earlier normalized terms because $n_r=n'_r$ and $A_r=A'_r$ for $r<u$. In the difference of the two expansions at infinity, the coefficient of $x^{-u}$ is
\[
 \left(\prod_{r<u}n_r\right)(A_u-A'_u)\ne0.
\]
Terms with $j>u$ are of order at most $x^{-u-1}$. The nonzero coefficient contradicts equality. Thus the state derivatives differ from $u$ onward, and the projected value derivatives $x z_{i,j-1}$ differ whenever $j>u$.

The product of the finitely many nonzero polynomial differences is nonzero, so some attainable choice of slopes lies outside its zero set. For a sufficiently small common nonzero $\delta$, every claimed difference then holds in a single decoder on a single input.
\end{proof}

\phantomsection\paragraph{Compatibility classes for two banks.}\label{app:classes}
Let $j$ index a pass and let pass $r$ read $\mathrm{KV}_{s_r}$ at every layer of a dense causal stack, with $1\le s_r\le r$. Assume at least two layers and two positions. A rule reading exactly two banks must use $\mathrm{KV}_1$ and some $\mathrm{KV}_j$ with $j>1$. For a fixed model, layout, input and positions, a prefix-cache identifier needs only $(j,s_j)$ to distinguish their writers. All passes before $j$ read $\mathrm{KV}_1$, so equal identifiers guarantee identical retained banks. Changing $s_j$ can change the second projection of pass $j$ at position two by Theorem~\ref{thm:copy}. Different $j$ select different projections even at position one, distinguished by the polynomial degrees above. This identifier assumes a single rule throughout the prefix.

In a four-pass schedule, a nonempty subset of passes $j$ through 4 must read $\mathrm{KV}_j$. There are seven, three and one such subsets for $j=2,3,4$, respectively. The first two cases permit either choice of $s_j$ and the last forces $s_4=4$. This gives five classes for eleven rules. The identifier is $(3,3)$ for $1131$ and $1133$, and $(3,1)$ for $1113$.

In eager BF16 vLLM on 128 development prompts per Ouro size, $1131$ and $1133$ differ on 220 of 256 prompt--model pairs. Exchanging prefix pages in both directions preserves all 512 replies through EOS or 64 IDs. Substituting pages from $1113$ changes 454 replies. On the shortest 32 prompts per size we also test all 48 ordered exchanges between distinct rules retaining the same banks. All 1,280 replies within classes match, while 1,494 of 1,792 across classes change.

\subsection{Distance after restoration}\label{app:expiry}
\begin{proof}[Proof of Theorem~\ref{thm:expiry}]
Let $a_0=0$ and $a_j=a_{j-1}+w_j$ for $1\le j\le k$. We show that after layer $D-k+j$ of the last writing stack, states agree at every position beyond $P+a_j$. At layer $D-k$ the changed read cannot affect its own projection, so only the updated state at $P$ may differ. For the induction step, a differing projection in layer $D-k+j$ must come from a position $v\le P+a_{j-1}$, since it uses the preceding layer's state. At any $i>P+a_j$, the local input agrees and $i-v>w_j$ for every such $v$. All potentially different projections have therefore expired at $i$, so the updated states agree there. Later scoring passes obey the same visibility limits and retain no cross-position state. Their logits agree beyond $P+a_k$, which gives $K=1+a_k$ since output one is predicted at $P$.

For sharpness, set every query and key to zero and add the mean of visible scalar values, including self, to the residual at each layer. Use positive initial coordinates and a strictly increasing value map, for instance the first coordinate after RMS normalization with a fixed nonzero second coordinate. Choose an earlier prompt position $v=1<P$ and run two passes there. At $P$, switch the layer-$(D-k)$ read of $v$ from pass~1 to pass~2. The earlier position's residual grows strictly, so the alternate value is larger.

All remaining dependencies are monotone. Restoration substitutes the ordinary value on the affected edge. For $w_j>0$, a changed state at $P+a_{j-1}$ supplies a strictly larger projection to $P+a_j$ through a positive attention weight. For $w_j=0$, the residual carries the difference at the same position. With dense reads permitting each last transfer, a logit that reads the final scalar differs at $K$. All other logits may be held fixed. This also separates the distributions at $K$.
\end{proof}

\paragraph{First greedy difference at $K$.}
The bound is attainable with free positional inputs and a pointwise readout with a rectifier. Set all token embeddings to zero. In the construction above, choose a large enough positive input at $P+K-1$ that the final scalars $h<h'$ there exceed all earlier ones. Causality leaves earlier outputs unchanged. Use logits $(0,\,2\max\{0,(x-h)/(h'-h)\}-1,\,-2)$ on final scalar $x$, with the last ID reserved for stopping. Both runs have identical logits before $K$ and choose different IDs at $K$.

\paragraph{From a common history to a distribution over answers.}
Let $\mu_t$ and $\nu_t$ be the laws of the first $t$ output IDs under a common sampling rule based on the current logits and emitted IDs. Stopping depends only on emitted IDs and the length cap. We repeat a stop indefinitely and treat the cap as a forced stop. For any supplied length-$K$ prefix $u$, the logits agree at every subsequent step on a common history. Thus for fixed $t\ge K$ both runs share a continuation kernel $R(v\mid u)$ over extensions $v$ of length $t-K$. Summing over extensions gives
\[
 \mathrm{TV}(\mu_t,\nu_t)
 =\tfrac12\sum_{u,v}|\mu_K(u)-\nu_K(u)|\,R(v\mid u)
 =\mathrm{TV}(\mu_K,\nu_K).
\]
Independent samples from this common kernel can differ. Under greedy decoding with fixed tie breaking, agreement through output $K$ guarantees identical suffixes. An earlier disagreement can change the history and invalidate the guarantee.

\paragraph{Extension to additional cross-token dependencies.}
In a finite directed acyclic graph of operations, let $w(u,v)$ be the maximum permitted distance along edge $u\to v$, zero for within-position operations. Include all temporal dependencies. Starting with $d=0$ at the changed read, we process reachable operations in topological order and maximize over reachable predecessors,
\[
 d(v)=\max_{u\to v}\{d(u)+w(u,v)\}.
\]
The same induction bounds the last potentially affected prediction by one plus the distance at the output. In Inkling~2 Mini the path from the last attention result through the attention and MLP convolutions has weights three and three. An unbounded dependency on a reachable path to the output gives no finite guarantee by this argument.

\sectionspace
\section{Execution Checks}\label{app:runtime}
\subsection{Visibility and numerical equality}\label{app:visibility}
For Ouro we use FlashAttention~\citep{dao2022flashattention} on pass~1 and Triton for controlled reads with fresh self KV. Fixed batches use eager BF16 on A800 GPUs (vLLM~0.11.1, 16-token pages). Asynchronous queues and RTX~3090 store and restart tests use vLLM~0.12.0. We disable automatic prefix caching throughout these tests.

Theorem~\ref{thm:copy} concerns exact arithmetic. In the controlled bytewise comparisons, we match token histories, positions, masks, operand order, arithmetic and kernels. We also fix batch shapes to preserve reduction order and compare logits or byte digests. Reuse ends before the first unmatched operation. If that operation is attention, the preceding projection remains reusable. These checks apply within each hardware configuration.

\paragraph{Work per request.}
For an unchunked prompt of length $P$, the strict prefix takes two passes per token. The last prompt token and the first $L-1$ generated inputs take four each, giving $2(P-1)+4L$ single-token stack evaluations for $11$ through the stop. At equal output length $L$, the split adds one evaluation. For the example in Appendix~\ref{app:questions} ($P=236$, $L=5$), synchronous execution takes 490 and 491 evaluations for $11$ and $01$, respectively. Asynchronous execution also processes the stop ID, giving 494 and 495.

Let $T_{\rm Plain}$ and $T_{01}$ denote total emitted IDs across $N$ requests. Plain omits one pass per request, so its additional work relative to $01$ is $4(T_{\rm Plain}-T_{01})-N$ evaluations, excluding calibration and padding. On the 2.6B panels in Table~\ref{tab:confirm}, the totals are 139,501 and 142,505 IDs on DROP and 54,592 and 47,871 on HotpotQA. Plain therefore saves 28,400 evaluations on DROP and adds 20,500 on HotpotQA.

\paragraph{Isolating a single late store.}
From 1,024 DROP discovery questions sorted by length, we take the fifth batch of eight in each block of 64. On these 128 prompts per size, separating the stores before the read reproduces joint execution. We then delay only the store at $P$ until immediately after the pass~2 read at $S$, restoring the intended KV before any other read. We compare both banks at every layer of $P$ and $S$, the only positions written in this step. Both executions receive the on-time run's $y_2$.

At layer $D$ the delay changes the argmax for $y_2$ on two prompts at 1.4B and none at 2.6B. At $D-1$ the corresponding counts are three and two for $y_2$, and zero and two for $y_3$.

\paragraph{Suffix sharing after restoration.}
We compare the suffix rule in Section~\ref{sec:temporary} with independent runs that recompute pass~2 at $P$ on the same engine. On cued requests, we restore the final projection of $\mathrm{KV}_2(P)$ after its last consumer at $S$. We compare logit digests through output 64 even after stops and truncate replies at the first stop or cap. The initial space triggers the rule 1,545 times at 1.4B and 1,405 times at 2.6B. Of these, 1,526 and 1,388 preserve $y_2$, respectively. Omitting restoration changes 65 and 46 of these replies.

To preserve row positions when $y_2$ differs, we rerun the full batch of four. This occurs in 18 and 17 of 512 batches at 1.4B and 2.6B, respectively.

\paragraph{Joint evaluation of three temporary writes.}
On 32 batches of four selected by hash, a third path substitutes the final projection of $\mathrm{KV}_1(P)$ for that of $\mathrm{KV}_2(P)$ until restoration. We share prompts, retain each path's logits for $y_2$, reuse private pages and execute distinct unfinished continuations sequentially with idle rows padded. Logits and token IDs match independent runs.

We average over all six execution orders for each size and output budget on synchronous vLLM~0.12.0 (RTX~3090). Times include prefill, grouping, padding and page management. With natural stops (cap 64), evaluating all continuations for 128 prompts takes 56.15 seconds at 1.4B and 153.41 seconds at 2.6B. Sharing only untriggered continuations reduces these times to 48.77 and 99.82 seconds. Sharing after two matching IDs further reduces them to 24.34 and 61.35 seconds ($2.00\times$ and $1.63\times$ speedups over sharing only untriggered continuations). With eight forced outputs, the corresponding reductions are from 31.08 to 16.01 seconds at 1.4B and from 60.80 to 30.88 seconds at 2.6B.

\sectionspace
\subsection{Asynchronous serving}\label{app:cost}
We interleave the 16 length groups from the 128-prompt store test, taking one prompt from each group in turn. On one idle RTX~3090, eager BF16 vLLM~0.12.0 schedules up to eight live requests asynchronously with 256 positions per step and 10\,GiB of KV. No timed request is preempted. Before timing, we verify that packed and separate execution agree on writes at $P$, all logits, token IDs, stops and schedules.

Packing additional queries can change the projection kernel. For pass~2 at the last prompt token we preserve the reduction order of vLLM's batch-invariant linear kernel. For each of four projection shapes and five row-count ranges, we time 20 tile shapes and keep the fastest match on synthetic inputs. All $4\times264$ tested widths match bytewise on this installation, including up to eight extra queries.

\begin{table}[ht]\centering\small
\caption{\textbf{Wall time to serve the same 128 prompts on one RTX~3090.} Entries are mean seconds over ten runs from first submission to queue drain. Ordinary uses the original $11$ projections. Matched uses the same tuned tiles as the separate and packed $01$ runs. The last column shows packed $01$ with vLLM's batch-invariant projections.}\label{tab:time}
\setlength{\tabcolsep}{9pt}
\begin{tabular}{@{}llrrrrr@{}}
\toprule
& & \multicolumn{2}{c}{$11$} & \multicolumn{3}{c}{$01$}\\
\cmidrule(lr){3-4}\cmidrule(l){5-7}
Ouro & Stop & Ordinary & Matched & Separate & Packed, tuned & Batch-invariant\\
\midrule
1.4B & Natural & 9.97 & 10.31 & 12.15 & 10.47 & 10.96\\
2.6B & Natural & 20.12 & 20.58 & 23.71 & 20.51 & 21.79\\
\addlinespace
1.4B & Eight & 9.50 & 9.85 & 11.55 & 9.89 & 10.36\\
2.6B & Eight & 18.43 & 19.07 & 22.47 & 19.16 & 20.32\\
\bottomrule
\end{tabular}
\end{table}

After warmup we balance the run order and the method immediately preceding each run. Times include scheduling and exclude initialization and validation. With natural stops capped at 64, switching from ordinary $11$ to $01$ changes output counts from 1,112 to 1,163 at 1.4B and from 1,208 to 1,184 at 2.6B. Tuning only the packed projections saves 4.4\% and 5.9\% with identical outputs in ten pairs per size. Packed $01$ peaks at 12.74 and 15.00\,GiB. With eight outputs, matched $11$ and packed $01$ agree on first-token logits and schedules. Section~\ref{sec:cost} uses unrounded totals.

\sectionspace
\paragraph{Answers under continuous admission.}
The separate quality test on RTX~3090 uses vLLM's batch-invariant projections for both $11$ and packed $01$, 192 pages of 16 tokens and 64 queues per policy. Queue $j$ takes record indices $j,j+64,\ldots$ in source order. We repeat the first and last queues to check reproducibility. The passage intervals use the same draws as Table~\ref{tab:fixed}, adjusted for three pairs among $11$, $01$ and the conditional rule at both sizes. They condition on the realized queues.

At 2.6B, $11$ and $01$ incur 657 and 526 preemptions. The split gains 432 questions and loses 109 ($p=1.78\times10^{-46}$), increasing correct answers from 3,134 to 3,457 ($3.39$ percentage points $[2.55,4.31]$). First-token logits differ on 5,273 requests and first token IDs on 33. At 1.4B the split gains 277 and loses 137 ($p=5.31\times10^{-12}$), increasing correct answers from 2,024 to 2,164 ($1.47$ points $[0.77,2.19]$).

\paragraph{Fixed corrections in the queue.}
For Table~\ref{tab:queues} we reuse the 64 streams. We fuse key rotation with page writes, correcting only the stored row at $P$. We verify logits, writes and replies against explicit stores, including forced preemption and cancellation. An unchanged store recovers ordinary $11$. The packed split retains batch-invariant projections, while $11$, Copy and the offsets use the original projections. On RTX~3090 this choice changes $11$'s exact matches from 3,134 to 3,135 at 2.6B and from 2,024 to 2,005 at 1.4B.

\begin{table}[ht]\centering\small
\caption{\textbf{Changing the write under continuous admission.} EM change compares Cue with ordinary $11$ on A800 and Plain with ordinary $11$ on RTX~3090, in percentage points. Counts give exact matches on 9,536 cued DROP requests. Cue and Plain estimate the offset with and without the cue, respectively. Time changes use the same hardware-specific comparisons on 128 separate requests with eight outputs each or natural stops. A dash marks an unmeasured policy.}\label{tab:queues}
\setlength{\tabcolsep}{6pt}
\begin{tabular}{@{}llrrrrrcrr@{}}
\toprule
& & \multicolumn{5}{c}{Correct answers} & & \multicolumn{2}{c}{Time change}\\
\cmidrule(lr){3-7}\cmidrule(l){9-10}
GPU & Ouro & $11$ & Copy & $01$ & Cue & Plain & EM change & Eight & Natural\\
\midrule
A800 & 1.4B & 2,015 & 2,240 & 2,154 & 2,172 & --- & $1.65\ [0.94,2.41]$ & $+0.20\%$ & $-0.84\%$\\
 & 2.6B & 3,115 & 3,399 & 3,439 & 3,440 & --- & $3.41\ [2.48,4.44]$ & $+0.96\%$ & $-1.55\%$\\
\addlinespace
RTX~3090 & 1.4B & 2,005 & 2,276 & 2,164 & 2,167 & 1,957 & $-0.50\ [-0.95,-0.09]$ & $+0.93\%$ & $-2.02\%$\\
 & 2.6B & 3,135 & 3,399 & 3,457 & 3,455 & 3,551 & $4.36\ [3.46,5.37]$ & $+0.79\%$ & $-0.60\%$\\
\bottomrule
\end{tabular}
\end{table}

On A800 at 2.6B, Cue gains 418 questions and loses 93 against ordinary $11$. First-token logits differ on 1,290 requests and first token IDs on 13. The split gains 97 and loses 98 against Cue, with 1,077 different replies. We compare all six pairs at both sizes in a family of twelve, resampling the 579 passages.

On RTX~3090 we reuse the split traces after matching the first and last stream at each size. We compare Plain against the four alternatives at both sizes, adjusting for eight comparisons. At 2.6B it gains 487 and loses 71 against ordinary $11$, gains 190 and loses 96 against the split ($+0.99$ points $[0.46,1.52]$), and gains 170 and loses 74 against Cue ($+1.01$ points $[0.53,1.49]$). At 1.4B it gains 65 and loses 113 against ordinary $11$.

\paragraph{Time for the fixed write on DROP.}
We time six paths in twelve balanced rounds after warmup. On A800 these include the unchanged fused store and matched $11$. With eight outputs at 2.6B, matched $11$ and the packed split have identical first-token logits and schedules. They take 8.41\% and 8.99\% longer than ordinary $11$. With natural stops Cue generates 1,153 tokens against 1,259 for ordinary $11$. At 1.4B Copy emits 1,307 against 1,110 and takes 24.97\% longer. With eight outputs it takes 0.11\% less time.

On RTX~3090 at 2.6B, the observed range of Plain's eight-output overhead relative to ordinary $11$ is 0.43\% to 0.99\% across the 12 timing rounds. With natural stops Plain generates 1,174 tokens against 1,208 for ordinary $11$.

\sectionspace
\paragraph{Longer replies on HotpotQA.}
We use the first 1,024 questions in the fixed hash order of Table~\ref{tab:confirm}, reusing Plain's offset. Each of four RTX~3090s serves eight streams of 32 prompts at 2.6B. After warmup we balance the order of the two methods and two output budgets within each card. Each stream admits four requests every two steps, with at most eight active. Under natural stopping, Plain and packed $01$ emit 8,505 and 7,830 IDs in 5,828 and 5,820 model calls. In 16 of the 21 streams with more Plain outputs the step count does not rise. Plain uses ordinary projections and $01$ uses the tuned tiles. Plain and packed $01$ differ on 32 first token IDs and solve 512 and 499 questions, respectively.

\sectionspace
For each stream we divide Plain's time from first submission to queue drain by that of packed $01$. We report the geometric mean across streams and resample whole streams within each GPU 200,000 times (seed 47). The predicted slowdown under natural stopping remains unresolved because the 95\% interval includes one. Dividing the natural-stop ratio by the eight-output ratio gives $0.995$ $[0.971,1.022]$. This comparison and the eight-output ratio use 97.5\% intervals.

\sectionspace
\subsection{Chunked-prefill restarts}\label{app:restart}
Each of the 128 inputs in Section~\ref{sec:restarts} contains three shared training examples and a GSM8K question~\citep{cobbe2021gsm8k}. Its last 208 IDs form three 64-token chunks $A,B,C$ and 16 test inputs. Ouro-1.4B runs 96 updates (four passes of 24 layers) with native within-chunk reads.

We sample one update uniformly in $B$ and redirect its read of $A$ to the same layer of a uniformly chosen different pass. For each pass in $C$, we independently draw a source pass of $B$ uniformly. Both the original and modified schedules use the same draws for $C$ (seed 47 plus the zero-based input index). Copying $C$ solely by its unchanged read indices corrupts 118 of 128 prefixes, changing 1,888 of 2,048 score vectors (logits) and 28 top IDs across 22 prompts.

Each prefix layer call processes 64 tokens. Full recomputation of $A,B,C$ takes 36,864 calls. The conservative and cutoff policies make identical decisions for $A$ and $B$ under the same storage budget. Four BF16 KV banks occupy 144\,MiB, and states saved at updates 24, 48 and 72 at every prefix position add 2.25\,MiB.

The conservative policy recomputes all of $C$ whenever any projection in $B$ lacks an equality guarantee, for a total of 20,088 calls. Applying the cutoff in Equation~\ref{eq:cut} to $C$ takes 18,216 calls, a 9.3\% reduction relative to the conservative policy. The cutoff copies $C$ in ten cases and restarts partway in 35, matching independent expression numbering. Both policies reproduce every prefix and all logits from full recomputation.

\sectionspace
\subsection{Propagation through convolutional state}\label{app:native}
We use vLLM revision \texttt{04eaaa35} in eager mode on an RTX~3090, with private pages for each pass. Dory1.0-4B uses two passes in BF16. Inkling~2 Mini uses the released quantized experts and three passes. To measure propagation at a fixed input length, we take the last 66 tokens of each of 128 Dolly 15k context and instruction pairs (revision \href{https://huggingface.co/datasets/databricks/databricks-dolly-15k/tree/bdd27f4d94b9c1f951818a7da7fd7aeea5dbff1a}{\texttt{bdd27f4d}}) under each model's own tokenizer.

At $P-1$, a private copy of the final recurrent layer reads first-pass history on its last pass. At $P$, only the final output attention layer ($D$ in the output stack, $k=0$) reads the resulting alternate KV from $P-1$. Immediately after that read, we restore the ordinary KV at $P-1$. We feed both executions the same subsequent token IDs from an ordinary greedy or temperature-one sampled history. These eleven inputs let us compare logits through output 12, even after a stop. We measure total variation as half the $\ell_1$ distance between temperature-one softmax vectors.

At output seven, Mini's logits differ on 104 of 128 greedy histories and 106 of 128 sampled histories. Restoring only the MLP convolution input at $P$ preserves the longer path. Restoring only the attention convolution input at $P$ leaves 125 differences at output four for each history type and none at outputs five through twelve. Restoring both convolution inputs at $P$ recovers all logits after output one.

\end{document}